\documentclass[10pt]{article}

\usepackage[letterpaper,textwidth=180mm,top=18mm,bottom=19mm]{geometry}
\usepackage{microtype}
\usepackage{amsmath,amssymb,amsthm,mathtools}
\usepackage{booktabs}
\usepackage{multirow}
\usepackage{graphicx}
\usepackage{xcolor}
\usepackage[round,authoryear]{natbib}
\usepackage{algorithm}
\usepackage{algpseudocode}
\usepackage{enumitem}
\usepackage{hyperref}

\ifdefined\pdfminorversion\pdfminorversion=7\fi
\DeclareFontShape{OT1}{cmr}{bx}{sc}{<->ssub*cmr/bx/n}{}
\DeclareFontShape{OT1}{cmr}{m}{scit}{<->ssub*cmr/m/it}{}
\makeatletter
\renewcommand{\@maketitle}{%
 \begingroup\centering
 {\LARGE\bfseries \@title\par}\vspace{6pt}
 {\normalsize\begin{tabular}[t]{c}\@author\end{tabular}\par}\vspace{4pt}
 {\small\@date\par}\vspace{3pt}
 \endgroup}
\let\paperorigcaption\@makecaption
\long\def\@makecaption#1#2{\begingroup\small\paperorigcaption{#1}{#2}\endgroup}
\makeatother

\definecolor{linkblue}{RGB}{24,78,119}
\hypersetup{
  colorlinks=true,
  linkcolor=linkblue,
  citecolor=linkblue,
  urlcolor=linkblue
}

\newtheorem{proposition}{Proposition}

\newcommand{\TC}{\mathrm{TC}}
\newcommand{\KL}{\mathrm{KL}}
\newcommand{\TV}{\mathrm{TV}}
\newcommand{\MI}{\mathrm{I}}
\newcommand{\E}{\mathbb{E}}
\newcommand{\Prb}{\mathbb{P}}
\newcommand{\Unif}{\mathrm{Uniform}}
\newcommand{\ESS}{\mathrm{ESS}}

\title{\textbf{Zero Total Correlation Is Not Enough: Input Routing Complexity, Projected Prefix Learnability, and Blind MI-Block Decomposition for Few-Step Discrete Alignment}}

\author{
  Yunxiao Liang \\
  School of Software, Xi'an Jiaotong University
}
\hypersetup{pdfauthor={Yunxiao Liang}}
\date{December 2026}

\begin{document}
\maketitle

\begin{abstract}
Few-step discrete generators must align with black-box rewards while preserving a diverse posterior. We show that any fixed coordinate order on a finite reward-tilted support can attain near-zero conditional total correlation (TC) when the source rank grid is sufficiently fine. One-step validity nevertheless differs by 94.1 percentage points on \textsc{DNA32}. On \textsc{QM9}, changing which input coordinates supply the rank digits increases one-step property total variation (TV) in all nine matched comparisons. For the \textsc{Greedy-CMI} target ordering, mean TV rises from 0.504 to 0.850 while the original prefix score stays at 0.757. Projecting prefix marginals onto fixed input coordinates raises Pearson correlation with observed TV from 0.448 to 0.969 across 36 models. On 12 prespecified new runs it ranks all 18 within-seed pairs correctly. We use conditional mutual information for fixed-order coupling and hierarchical mutual information for blind block partitioning. On \textsc{QM9}, one-step \textsc{Greedy-CMI} reaches a 40.38\% strict hit rate. The first tested \textsc{PairFlow-Native} sampler to meet both its hit and TV targets takes $15.5\times$ as long on the same H200, although only 3.54\% of \textsc{Greedy-CMI} hits are novel. On \textsc{Graph64} and a 68-nucleotide \textsc{xpt} target, \textsc{Rev-MI-Block} wins 120 of 120 Holm-adjusted comparisons with five parallel or distilled flows at four and eight evaluations. The preferred sampler depends on topology and budget. \textsc{Block-AR} leads on nested \textsc{xpt}, and \textsc{PairFlow-Native} leads on \textsc{QM9} at eight and sixteen evaluations.
\end{abstract}
\begin{figure}[!hb]
  \centering
  \includegraphics[width=\linewidth]{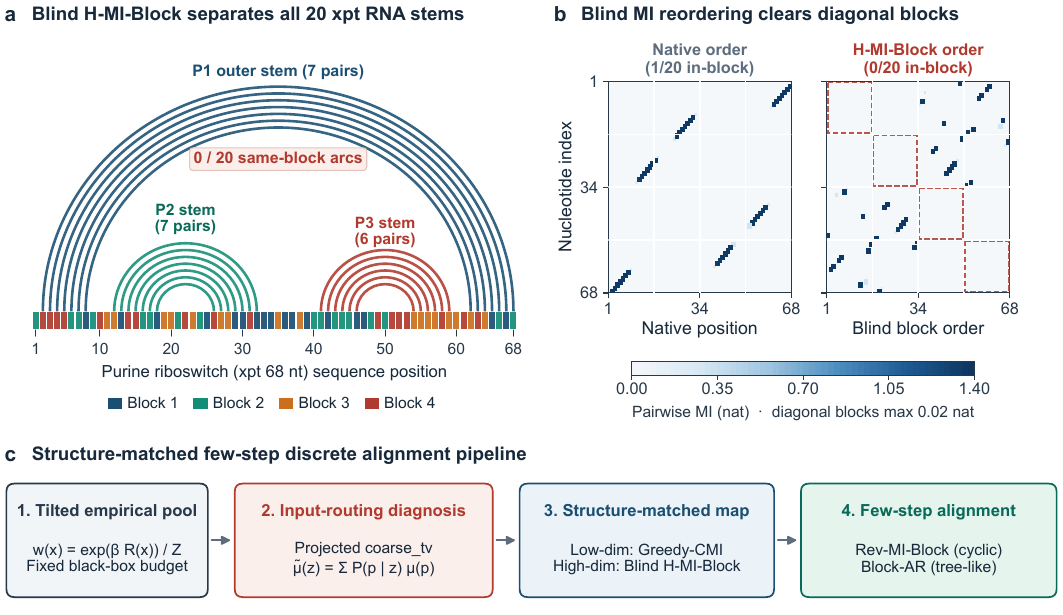}
  \caption{\textbf{Blind mutual-information structure discovery and our structure-matched alignment pipeline.}
(a) Base-pair arc diagram of the real 68-nucleotide \textsc{xpt} purine riboswitch colored by blind 4-block \textsc{H-MI-Block} assignments computed solely from the tilted empirical pool: all 20 true Watson--Crick stems (P1, P2, P3) strictly cross distinct blocks ($0/20$ within-block pairs).
(b) Empirical $68\times 68$ pairwise MI matrix before (native order) and after blind \textsc{H-MI-Block} reordering, clearing all four $17\times 17$ diagonal blocks (max $0.02\text{ nat}$).
(c) Single-row alignment pipeline matching input-routing diagnosis and update rule to dependency structure.}
  \label{fig:overview}
\end{figure}
\clearpage
\section{Introduction}
\label{sec:intro}

Discrete flow matching (DFM) and discrete diffusion models \citep{austin2021d3pm,campbell2024dfm,gat2024dfm,sahoo2024mdlm} have become versatile generative priors for structured discrete spaces, including molecular graphs \citep{vignac2023digress,qin2025defog}, biological sequences \citep{wang2025drakes}, and combinatorial engineering designs. In black-box alignment, one seeks samples from a reward-tilted posterior $p^*(y) \propto p_{\text{ref}}(y)\exp(\beta r(y))$ governed by a non-differentiable evaluator $r(y)$ while preserving multi-modal posterior calibration. Because standard iterative discrete samplers require $64$--$128$ network function evaluations (NFEs), recent work has pursued progressive self-distillation (\textsc{SDTT} \citep{deschenaux2025sdtt}), dimensional-correlation distillation (\textsc{Di4C} \citep{hayakawa2025di4c}), discrete flow maps \citep{roos2026categorical,potaptchik2026dfm}, online policy optimization \citep{su2026domino,li2026flowmapgrpo}, and low-total-correlation source--target coupling \citep{yoo2025redi,park2025pairflow,guo2026rewardtransport,lin2026qatfm}.

A central theoretical quantity in few-step discrete generation is \emph{conditional total correlation} $\TC(Y \mid X_0) = \sum_{i=1}^L H(Y_i \mid X_0) - H(Y \mid X_0)$, which equals the irreducible one-step factorization KL divergence under exact conditional marginals \citep{yoo2025redi}. This motivates designing couplings with $\TC(Y \mid X_0) \to 0$. Figure~\ref{fig:overview} illustrates blind mutual-information structure discovery and our structure-matched alignment pipeline. In this work, we demonstrate that full-resolution zero $\TC$---and even low latent-prefix $\TC$---fails to predict finite-capacity neural learnability, and we establish a mechanistic and empirical framework centered on three core contributions:

\begin{enumerate}[leftmargin=1.5em,itemsep=2pt]
  \item \textbf{From the Zero-TC Paradox to the Routing-Complexity Paradox (Section~\ref{sec:theory}).} We prove that on any finite reward-tilted empirical support $S$ paired with a uniform rank grid $B \gg S$, \emph{every} fixed coordinate ordering trivially achieves $\TC_\pi(Y \mid X_0) \le \min(1,(S-1)/B)(L-1)\ln K \approx 0$ (Proposition~\ref{prop:zero-tc}), yet empirical one-step validity differs by \textbf{94.1 pp} on \textsc{DNA32} (persisting at $64\times$ capacity, $7.66\text{M}$ params) and \textbf{32.4 pp} in three-seed mean strict hit ($40.38\%$ vs.\ $7.96\%$, with a 34.4 pp gap at seed 29) on standard \textsc{QM9} molecular graphs. Crucially, when our initial coarse-prefix diagnostic ($\text{coarse\_tv}$) failed on \textsc{QM9} ($r=0.434$), causal intervention revealed a deeper \emph{Routing-Complexity Paradox}: holding target distribution, $\TC_{\text{full}} \approx 0$, and latent $\text{coarse\_tv}=0.757$ strictly identical, switching from fixed-coordinate prefix reading to adaptive tree routing (\textsc{QAT-Tree}, $106$--$108$ distinct 4-step paths) worsens actual one-step $\TV$ from \textbf{0.504 to 0.850} for the \textsc{Greedy-CMI} ordering, with the same direction in all nine swaps. We derive an exact fixed-input projection and routing-penalty identity (\emph{Projected $\text{coarse\_tv}$}, Proposition~\ref{prop:proj-coarse-tv}) that collapses to $\text{coarse\_tv}$ for fixed orders while lifting \textsc{QM9} Pearson correlation across 36 models from \textbf{0.448 to 0.969} ($r=0.990$, $p=0.00070$ on 12 prespecified new fits; $r=0.990$ on nine additional routing runs).

  \item \textbf{MI-Guided Fixed-Order Coupling and Blind Block Decomposition (Section~\ref{sec:method}).} Guided by Proposition~\ref{prop:proj-coarse-tv}, we eliminate adaptive routing overhead via fixed-order \emph{greedy conditional mutual-information} quantile coupling (\textsc{Greedy-CMI} + \textsc{RollAnchor}) for 1--4 NFE alignment. For high-dimensional structured domains where 1D prefixes saturate, we introduce zero-prior recursive minimum-within-block MI partitioning (\textsc{H-MI-Block}) paired with bidirectional block updates (\textsc{Rev-MI-Block}, zero extra parameters), and derive the exact two-state Markov chain proving an irreducible $O(1/N)$ factorized collision ceiling on RNA Watson--Crick stems (Proposition~\ref{prop:bayes-rna}: $0.32\%$ at 4 NFEs, $95.41\%$ at 512 NFEs; empirically matched at $95.51\%$).

  \item \textbf{Iso-NFE Validation Against Mainstream Baselines and Transparent Boundaries (Section~\ref{sec:experiments}).} Across nine benchmarks---\textsc{QM9} molecular graphs ($L=45, K=5$), four 64-node graph topologies (\textsc{Graph64}), real 68-nt \emph{B.\ subtilis} \textsc{xpt} riboswitch folding (\textsc{ViennaRNA}), two native \textsc{EPANET 2.2} hydraulic networks (\textsc{Net3}, \textsc{Balerma-64}), three synthetic suites, and a raw-SMILES \textsc{ZINC-250k} negative check---all $10.11\text{M}$ independently reverse-audited endpoints show: (i) on standard \textsc{QM9}, \textsc{Greedy-CMI} ranks first across 1--4 NFEs ($40.38\%$ one-step hit vs.\ $1.95\%$ \textsc{Di4C}, $0.13\%$ \textsc{SDTT}, $0.10\%$ \textsc{ReDi}/\textsc{PairFlow-Native}, $11.38\%$ online \textsc{FlowMap-GRPO-Fix}), achieving a true \textbf{$15.5\times$} iso-quality H200 speedup vs.\ 16-step \textsc{PairFlow-Native} ($5.22$ vs.\ $81.03\text{ ms}$) with an explicitly reported one-step novelty trade-off; (ii) on \textsc{Graph64} and \textsc{xpt}, \textsc{H-MI-Block} blindly recovers \textbf{0/114} within-block edges ($15/15$ pools) and \textbf{0/20} RNA stem pairs ($9/9$ pools), and \textsc{Rev-MI-Block} wins \textbf{120/120} Holm tests at 4--8 NFEs against all five parallel/distilled discrete flows (\textsc{SDTT}, \textsc{Di4C}, \textsc{ReDi}, \textsc{PSD/LSD-Distill}, \textsc{Offline-FM}); (iii) on five-seed low/mid-dim tasks, \textsc{Greedy-CMI} wins \textbf{47/48} Holm tests with \textbf{$40.9\times$--$56.9\times$} A800 latency ratios relative to the 64-step teacher; and (iv) honest boundaries emerge cleanly where \textsc{H-MI-Block + Block-AR} (tree-like \textsc{xpt}), \textsc{PairFlow-Native} (8--16 NFEs on \textsc{QM9}/\textsc{Graph64}), and low-KL online GRPO excel (complete regime map in Appendix~\ref{app:regime}).
\end{enumerate}

\section{The Zero-TC Paradox and the Routing-Complexity Paradox}
\label{sec:theory}

Let $\mathcal{Y} = \{0,\dots,K-1\}^L$ be a discrete product space. Given base prior $p_{\text{ref}}$, black-box reward $r: \mathcal{Y} \to \mathbb{R}$, and inverse temperature $\beta > 0$, we target $p^*(y) \propto p_{\text{ref}}(y)\exp(\beta r(y))$. An offline budget of $N$ draws defines a single-tilted empirical target $\hat{p}^*(y)$ over support size $S$ with effective sample size $\ESS = (\sum_j w_j)^2 / \sum_j w_j^2$. Under a $K_{\text{step}}$-step ordered block partition $\mathcal{B}=(B_1,\dots,B_{K_{\text{step}}})$ paired with a source--target coupling $\gamma(X_0, Y)$, the chain rule of KL divergence bounds the Bayes-optimal factorized approximation error by
\begin{equation}
  \KL\!\left(p^*(Y) \,\big\|\, q_{\mathcal{B},\gamma}(Y)\right) \;\le\; \underbrace{\TC_\gamma(Y_{B_1} \mid X_0)}_{\text{Step-1 coupling residual TC}} \;+\; \sum_{k=2}^{K_{\text{step}}} \underbrace{\TC_\gamma(Y_{B_k} \mid X_0, Y_{B_{<k}})}_{\text{Within-block conditional TC at step } k}.
  \label{eq:block-kl}
\end{equation}

\subsection{Finite-Support Zero-TC Triviality}
\begin{proposition}[Finite-Support Zero-TC Triviality]
\label{prop:zero-tc}
Let $\hat{p}^*$ be any discrete distribution supported on $S$ atoms in $\{0,\dots,K-1\}^L$, and let $\pi$ be any coordinate permutation. Suppose $X_0 \sim \Unif(\mathcal{Y})$ is mapped via its $m$-digit prefix under $\pi$ to $B = K^m$ equal-width rank cells ($m \le L$) and coupled to $\hat{p}^*$ by matching cell intervals to the $\pi$-lexicographically sorted empirical CDF. Then for \emph{every} permutation $\pi$,
\begin{equation}
  \TC_\pi(Y \mid X_0) \;\le\; \min\!\left(1,\, \frac{S-1}{B}\right)(L-1)\ln K.
  \label{eq:zero-tc-bound}
\end{equation}
\end{proposition}
\begin{proof}[Proof sketch (full proof in Appendix~\ref{app:proofs})]
The empirical CDF has $S-1$ interior jumps, so at most $S-1$ of the $B$ rank cells contain multiple target atoms; every remaining cell is deterministic ($\TC=0$), and each split cell contributes at most $(L-1)\ln K$.
\end{proof}

For the empirical grids, Eq.~\eqref{eq:zero-tc-bound} gives bounds of $3.84\times 10^{-4}$ nats on \textsc{DNA32} and $2.02\times 10^{-4}$ on \textsc{Net3}. In our five-seed coupling study (Appendix~\ref{app:capacity}), the \textsc{DNA32} couplings have $\TC_{\text{full}} <10^{-4}$ nats, yet five-seed mean validity is $94.63\%$ for \textsc{Greedy-CMI} and $0.53\%$ for \textsc{QAT-Tree}. Separately, \textsc{Reward-RandTie} rises only from $0.20\%$ to $0.29\%$ when parameter count grows from $0.12$M to $7.66$M at seed 17 (Appendix~\ref{app:capacity}). On \textsc{QM9} ($B=5^{22}$), mean hit rates are $40.38\%$ and $7.96\%$, and mean property TV is $0.5037$ and $0.8720$, respectively. The TV difference between these means is $0.3683$. The full span across the original 15 individual runs is $0.3843$.

\subsection{The Routing-Complexity Paradox and Fixed-Input Projected \texorpdfstring{$\text{coarse\_tv}$}{coarse\_tv}}
A natural first explanation is finite prefix resolution: for a fixed $r$-digit prefix bucket $p = (X_{0,\pi_1},\dots,X_{0,\pi_r})$, compute the ideal product mixture $q_{\text{lat}}(y) = \sum_p \Prb(p)\prod_{j=1}^L \mu_{p,j}(y_j)$ where $\mu_{p,j} = p_\gamma(Y_j \mid p)$, yielding $\text{coarse\_tv} := \TV(\hat{p}^*, q_{\text{lat}})$. Across 165 fixed-order couplings on \textsc{Ising12}, \textsc{DNA32}, and \textsc{Net3}, $\text{coarse\_tv}$ achieves pooled Spearman/Pearson correlation \textbf{0.912 / 0.876} (task-centered \textbf{0.912 / 0.918}) vs.\ $-0.256 / -0.242$ for $\TC_{\text{full}}$ (Appendix~\ref{app:capacity}).

\paragraph{Failure of Naive $\text{coarse\_tv}$ on Adaptive Couplings (\textsc{QM9}).}
Surprisingly, on 15 \textsc{QM9} runs spanning both fixed-order couplings and adaptive quantile trees (\textsc{QAT-Tree} \citep{lin2026qatfm}), naive $\text{coarse\_tv}$ dropped to Pearson $r = 0.434$ (failing our pre-registered $0.75$ gate): it scored \textsc{QAT-Tree} ($0.824$) \emph{easier} than \textsc{Reward-RandTie} ($0.883$), yet actual one-step $\TV$ reversed ($0.872$ vs.\ $0.615$). Increasing probe samples ($4{,}096 \to 16{,}384$, $r=0.443$) or prefix depth ($r \in \{2,\dots,6\}$, $r \le 0.537$) did not fix the inversion.

\paragraph{Root Cause: Input Routing Complexity.}
Inspection of the three \textsc{QAT-Tree} seeds revealed \textbf{106, 108, and 106 distinct 4-step coordinate-reading paths} depending on previous token values; selecting the 4 most-frequently read coordinates covered only $1.88$--$2.06$ digits per path on average (vs.\ $4.00$ for any fixed order). Naive $\text{coarse\_tv}$ secretly performed this conditional tree routing \emph{on behalf of the Transformer}, hiding the difficulty of learning dynamic coordinate lookup in a single forward pass.

\begin{proposition}[Fixed-Input Finite-Resolution Projection (\emph{Projected $\text{coarse\_tv}$})]
\label{prop:proj-coarse-tv}
Let a coupling $\gamma$ assign each source $X_0$ to a depth-$r$ prefix path $p = \mathcal{R}(X_0)$ with conditional output marginals $\mu_{p,j}(y_j) = p_\gamma(Y_j=y_j \mid p)$, and let $X_S = (X_{0,i})_{i\in S}$ ($|S|=r$, chosen as the $r$ highest-visit coordinates under $\mathcal{R}$) be a fixed $r$-coordinate input window satisfying within-path conditional independence $Y \perp X_S \mid p$. Then the KL-optimal factorized one-step predictor $q(y \mid z)=\prod_{j=1}^L q_j(y_j \mid z)$ given $X_S=z$ has exact per-coordinate marginals
\begin{equation}
  \widetilde{\mu}_{z,j}(y_j) \;=\; \sum_p \Prb(p \mid X_S = z)\,\mu_{p,j}(y_j),
  \label{eq:proj-mu}
\end{equation}
inducing the fixed-input projected mixture $\widetilde{q}_S(y) = \sum_z \Prb(X_S=z)\prod_{j=1}^L \widetilde{\mu}_{z,j}(y_j)$ and error $\text{Proj-coarse\_tv}(\gamma; S) := \TV(\hat{p}^*, \widetilde{q}_S)$. Moreover:
(i) for any fixed-order coupling ($\mathcal{R}(X_0)$ reads a deterministic set $S$), $\Prb(p \mid X_S=z) \in \{0,1\}$ and $\text{Proj-coarse\_tv}$ reduces \emph{identically} to naive $\text{coarse\_tv}$;
(ii) restricting a factorized one-step predictor from the full routing path $p$ to the fixed window $X_S$ increases its minimum achievable cross-entropy loss $\mathcal{L}^*_{\mathrm{CE}}(\cdot) := \min_{q=\prod_j q_j(\cdot \mid \cdot)} \E[-\log q(Y \mid \cdot)]$ by the exact non-negative routing penalty
\begin{equation}
  \mathcal{L}^*_{\mathrm{CE}}(X_S) - \mathcal{L}^*_{\mathrm{CE}}(p)
  \;=\; \sum_{j=1}^L I(Y_j;\, p \mid X_S)
  \;=\; \E_{p, X_S}\!\left[\KL\!\left(\prod_{j=1}^L \mu_{p,j} \,\Big\|\, \prod_{j=1}^L \widetilde{\mu}_{X_S,j}\right)\right] \;\ge\; 0,
  \label{eq:routing-penalty}
\end{equation}
which is strictly positive whenever distinct paths $p$ sharing $X_S=z$ induce distinct marginals $\mu_{p,j}$. In contrast, conditional total correlation obeys the exact identity $\TC(Y \mid X_S) - \TC(Y \mid p) = \sum_{j=1}^L I(Y_j;\, p \mid X_S) - I(Y;\, p \mid X_S)$, which is guaranteed non-negative in the deterministic-path limit ($\TC(Y\mid p)=0$) but need not be monotone in general when synergistic joint dependence makes $I(Y;\, p \mid X_S) > \sum_{j=1}^L I(Y_j;\, p \mid X_S)$.
\end{proposition}

\begin{table}[t!]
  \centering
  \caption{\textbf{Adaptive source reading worsens one-step TV in all nine matched pairs.} For each order, we hold the target, weights, seed and latent prefix score fixed. Left columns give three-seed means. Right columns use 16,384 probe draws per estimate. The nine additional fits exclude the fully adaptive endpoint reused from the prespecified set.}
  \label{tab:routing-causal}
  \resizebox{\linewidth}{!}{%
  \begin{tabular}{lcccc|lccc}
    \toprule
    \multicolumn{5}{c|}{\textbf{Causal Source-Reading Swap (3-seed mean, identical naive $\text{coarse\_tv}$)}} & \multicolumn{4}{c}{\textbf{Predictor Correlation Across 36 \textsc{QM9} Models}} \\
    Target Ordering & Naive $\text{coarse\_tv}$ & Fixed Read $\TV\downarrow$ & Tree Read $\TV\downarrow$ & $\Delta\TV$ (3/3 seeds) & Validation Subset & $n$ & Naive $r$ & \textbf{Projected $r$ ($\rho$)} \\
    \midrule
    \textsc{Greedy-CMI} & 0.757 & \textbf{0.504} & 0.850 & $+0.347$ & Historical dev set & 15 & 0.443 & \textbf{0.950} (0.914) \\
    \textsc{QAT}        & 0.824 & \textbf{0.589} & 0.872 & $+0.283$ & Pre-locked new methods & 12 & 0.507 & \textbf{0.990} (0.965) \\
    \textsc{Reward-RandTie} & 0.883 & \textbf{0.615} & 0.924 & $+0.310$ & Added doses (0, 20, 60\%) & 9 & 0.011 & \textbf{0.990} (0.883) \\
    \cmidrule(lr){1-5}\cmidrule(lr){6-9}
    \multicolumn{5}{l|}{Dose gradient (\textsc{Greedy} $0/20/60/100\%$ tree): Naive $=0.757$ flat; Proj $=0.757\to 0.966$; Actual $=0.500\to 0.850$.} & \textbf{All combined (desc.)} & \textbf{36} & 0.448 & \textbf{0.969} (0.966) \\
    \bottomrule
  \end{tabular}}
\end{table}

\begin{figure}[!htbp]
  \centering
  \includegraphics[width=\linewidth]{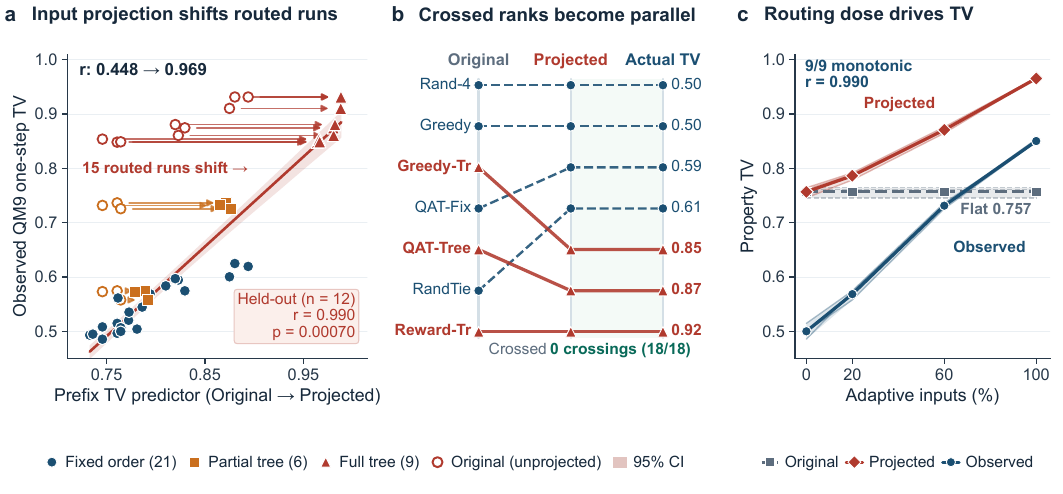}
  \caption{\textbf{Fixed-input projection resolves routing-induced misranking on \textsc{QM9} (36 models, 3 seeds).}
(a) Horizontal shift vectors trace the 15 adaptive/partial-routing runs from original $\text{coarse\_tv}$ (hollow circles, $r=0.448$) to \emph{Projected $\text{coarse\_tv}$} (filled markers, $r=0.969$; shaded 95\% bootstrap CI; held-out $n=12$: $r=0.990$, $p=0.00070$).
(b) Three-column rank migration slopegraph across the seven fixed and matched tree-routed couplings: crossed original rankings become perfectly parallel between \emph{Projected $\text{coarse\_tv}$} and observed one-step TV ($0$ crossings; $18/18$ within-seed held-out pairs exact).
(c) Varying adaptive tree input fraction ($0\%\to 20\%\to 60\%\to 100\%$): original $\text{coarse\_tv}$ stays flat ($0.757$) while projected and observed TV rise monotonically ($9/9$ steps, $r=0.990$).}
  \label{fig:routing}
\end{figure}

\paragraph{Direct Causal Verification (Table~\ref{tab:routing-causal}, Figure~\ref{fig:routing}).}
We ran 21 new controlled \textsc{QM9} trainings ($42{,}000$ updates, zero new training scores) and re-evaluated all 36 models ($1.55\text{M}$ reverse-audited RDKit evaluations). Holding target CDFs, weights, and naive $\text{coarse\_tv}$ strictly identical, swapping only fixed vs.\ tree source reading worsened 1-step $\TV$ in \textbf{9/9 paired interventions} ($0.504$ vs.\ $0.850$ for \textsc{Greedy-CMI} at identical $\text{coarse\_tv}=0.757$). Varying the adaptive-routing fraction from $0\%$ to $20\%$, $60\%$, and $100\%$ left naive $\text{coarse\_tv}$ constant at $0.757$ while actual $\TV$ rose monotonically ($0.500\to 0.568\to 0.731\to 0.850$), tracked by \emph{Projected $\text{coarse\_tv}$} in all nine adjacent changes ($r=0.990$ on the nine added fits at 0, 20 and 60\%). Across the 12 prespecified fits of four new variants, \emph{Projected $\text{coarse\_tv}$} raised Pearson $r$ by $+0.483$ (95\% CI $[0.101, 1.123]$, paired bootstrap $p=0.00070$, $18/18$ within-seed pairs exact, $r=0.987$ under fresh 16k sampling). Three caveats are preserved: (1) it recovers cross-routing \emph{ranking} while absolute $\TV$ prediction requires linear calibration (cross-seed MAE $0.041$); (2) on the 12 new runs, $\Delta r$ vs.\ $\TC_{\text{full}}$ has $p=0.063$; and (3) the lower endpoint for $\Delta r$ against the original probe reaches zero when resampling entire methods. Generalization beyond \textsc{QM9} remains open.

\section{MI-Guided Coupling and Blind Block Decomposition}
\label{sec:method}

Propositions~\ref{prop:zero-tc}--\ref{prop:proj-coarse-tv} directly prescribe two lightweight, domain-agnostic alignment tools built on the same dual-time Transformer $f_\theta(x_s, s, t)$ (pseudocode and hyperparameters in Appendix~\ref{app:alg}):

\paragraph{1. Fixed-Order Quantile Coupling (\textsc{Greedy-CMI + RollAnchor}) for 1--4 NFE Regimes.}
To eliminate adaptive routing complexity while concentrating target dependencies into the leading fixed source digits, \textsc{Greedy-CMI} estimates Miller--Madow bias-corrected pairwise MI $\widehat{\MI}_{\text{MM}}(Y_i;Y_j) = \max(0, \widehat{\MI}_{\hat{p}^*}(Y_i;Y_j) - (K_i-1)(K_j-1)/(2\ESS))$ from the tilted pool $\hat{p}^*$, picks root $\pi_1 = \arg\max_i \sum_{j\neq i}\widehat{\MI}_{\text{MM}}(Y_i;Y_j)$, and greedily appends $\pi_{t+1} = \arg\max_{j\notin \pi_{1:t}}\widehat{\MI}_{\text{MM}}(Y_j; Y_{\pi_{1:t}})$. Sorting $\hat{p}^*$ lexicographically by $\pi$ and matching fixed source ranks $R_\pi(X_0)$ to the weighted empirical CDF defines a zero-routing, exact-marginal coupling $\gamma_{\text{CMI}}$. Pairing $\gamma_{\text{CMI}}$ with stop-gradient rollout anchoring (\textsc{RollAnchor}) keeps multi-step grids calibrated without exposure bias.

\paragraph{2. Blind Hierarchical MI Partitioning (\textsc{H-MI-Block}) and Bidirectional Block Flow (\textsc{Rev-MI-Block}).}
When 1D prefix coupling saturates on high-dimensional structured domains ($L \ge 45$--$68$), Eq.~\eqref{eq:block-kl} calls for placing strongly coupled variables into \emph{different} blocks. Given \emph{only} the tilted pool $\hat{p}^*$---zero access to graph edges, molecular bonds, or RNA base pairs---\textsc{H-MI-Block} recursively bipartitions $\{1,\dots,L\}$ into balanced halves minimizing within-block $\sum_{i,j\in V_L} M_{ij} + \sum_{i,j\in V_R} M_{ij}$ via degree-sorted assignment plus improving swaps ($<0.4\text{ s}$ CPU), yielding $K_{\text{blk}}\in\{2,4,8\}$ blocks and leaf order $\pi_{\text{hier}}$. We test two zero-extra-parameter decoders sharing this identical blind \textsc{H-MI-Block} order:
\begin{itemize}[leftmargin=1.5em,itemsep=1pt]
  \item \textbf{\textsc{Rev-MI-Block}:} Uses the dual-time Transformer's $(s<t)$ mode for coupled forward drafting on discrete states and $(s>t)$ mode for parallel block-Gibbs revision (re-noising block $B_b$ while conditioning on clean discrete complement $Y_{-B_b}$). Within 8 NFEs, \emph{2-block revision} revises two halves twice after 4-step drafting; \emph{4-block revision} revises four quarters once.
  \item \textbf{\textsc{Block-AR} (Clean-Prefix Baseline):} Sequentially decodes the exact same blind \textsc{H-MI-Block} partition with absorbing zero vectors on uncommitted blocks, no quantile coupling, and no revision.
\end{itemize}

\paragraph{3. Exact Factorized Collision Ceiling on RNA Stems.}
Why do standard parallel uniform flows collapse at 4--8 NFEs on RNA inverse folding?
\begin{proposition}[Exact Two-State Markov Ceiling for Factorized Uniform Discrete Flow]
\label{prop:bayes-rna}
For $P$ independent uniform Watson--Crick pairs $(Y_i, Y_j) \in \{\text{AU},\text{UA},\text{GC},\text{CG}\}$ under the standard $N$-step uniform flow kernel $q(x'_u \mid x_i, x_j) = (1-\lambda_k)\delta_{x_u} + \lambda_k p^*(Y_u \mid x_i, x_j, s_k)$ ($\lambda_k = 1/(N-k)$) with exact Bayes-optimal marginals $p^*$, pair agreement $p_{\text{agree}}(k)$ satisfies an exact two-state recurrence (Appendix~\ref{app:proofs}). For $P=20$, even an infinite-capacity exact Bayes oracle attains whole-sequence WC compatibility with an argmax final readout of \textbf{$0.32\%$} at $N=4$ (\texttt{stoch} $0.08\%$), \textbf{$4.74\%$} at $N=8$ ($3.40\%$), \textbf{$21.48\%$} at $N=16$, \textbf{$82.78\%$} at $N=128$ ($82.68\%$), and \textbf{$95.41\%$} at $N=512$.
\end{proposition}
Whenever paired bases disagree near $t\to 1$, the posterior assigns symmetric $50/50$ mass to both complementary pairs, creating an irreducible $O(1/N)$ factorized collision barrier. Splitting $5'$ and $3'$ stem ends across blocks via blind \textsc{H-MI-Block} removes this symmetry ambiguity in 2 steps.

\section{Experiments Across Nine Benchmarks}
\label{sec:experiments}

All experiments enforce equal black-box oracle budgets, identical frozen Transformer backbones per benchmark, Holm-corrected paired bootstrap tests ($20{,}000$ resamples), same-GPU zero-external-SM timing (never mixing A800 and H200 hardware), and $100\%$ independent reverse-order replay auditing ($10{,}107{,}844$ endpoints, zero flips; full ledger in Appendix~\ref{app:audit}). We distinguish same-NFE quality, latency at a joint hit and TV threshold, and direct timing ratios at different budgets.

\subsection{Standard Molecular Benchmark: \textsc{QM9} Discrete Graphs (\texorpdfstring{$L=45, K=5$}{L=45, K=5}, H200)}
\label{sec:exp-qm9}
\paragraph{Setup.} Following \textsc{DiGress}/\textsc{DeFoG} \citep{vignac2023digress,qin2025defog}, we encode canonical \textsc{QM9} \citep{ramakrishnan2014qm9} molecules ($\le 9$ heavy atoms in $\{\text{C},\text{N},\text{O},\text{F}\}$, $100{,}000/13{,}000/20{,}753$ split) as length-$45$, $K=5$ sequences ($9$ atom tokens + $36$ upper-triangular bond tokens). A shared 8.5M uniform base Transformer achieves $89.60\%$ RDKit connected validity and $99.40\%$ uniqueness at 128 steps. The deterministic RDKit multi-objective reward combines $\mathrm{QED}$, normalized $\mathrm{SA}$, $\mathrm{LogP}\in[0.5,2.5]$, and ring presence ($N_{\text{ring}}\ge 1$) for valid connected molecules with $\ge 5$ heavy atoms; strict hits require $\mathrm{QED}\ge q^*$, $\mathrm{SA}\le 3.5$, $\mathrm{LogP}\in[0.5,2.5]$, and $N_{\text{ring}}\ge 1$ ($\beta$-tilted 65k reference hit $70.48\%$, symmetric 12-bucket $\TV_{\text{prop}}$). Across three seeds $\{29,41,53\}$ ($32{,}768$ oracle budget, $2{,}000$ updates), we compare \textsc{Greedy-CMI}, \textsc{Rev-MI-Block}, and \textsc{Block-AR} against mainstream few-step baselines: \textsc{SDTT} \citep{deschenaux2025sdtt}, \textsc{Di4C} \citep{hayakawa2025di4c}, \textsc{ReDi} \citep{yoo2025redi}, canonical non-rollout \textsc{PairFlow-Native} \citep{park2025pairflow}, \textsc{PSD/LSD-Distill} \citep{potaptchik2026dfm}, reference-repaired online \textsc{FlowMap-GRPO-Fix} (dev seed 29 sweep $\to$ held-out $\{41,53\}$), and \textsc{Teacher-128} direct truncation.

\begin{table}[t!]
  \centering
  \caption{\textbf{Standard \textsc{QM9} three-seed iso-NFE comparison (Strict Hit \% / $\TV_{\text{prop}}\downarrow$).} Bold marks best per NFE. Rightmost column gives the first tested NFE ($\in\{1,2,4,8,16\}$) matching \textsc{Greedy-CMI}'s 1-step hit \emph{and} $\TV$ simultaneously (same H200 GPU, $0\%$ external SM).}
  \label{tab:qm9}
  \resizebox{\linewidth}{!}{%
  \begin{tabular}{lcccccc}
    \toprule
    Method (\textsc{QM9}, $L=45, K=5$) & 1 NFE & 2 NFE & 4 NFE & 8 NFE & 16 NFE & Iso-Quality NFE (H200 ms) \\
    \midrule
    \textbf{\textsc{Greedy-CMI} (Ours, 1-step)} & \textbf{40.38} / \textbf{.5037} & \textbf{39.19} / \textbf{.4966} & \textbf{39.32} / .4854 & 37.76 / .5064 & 36.85 / .5178 & \textbf{1} (\textbf{5.22 ms}) \\
    \textbf{\textsc{Rev-MI-Block} (Ours, block)} & --- & 7.57 / .7720 & 19.86 / .5970 & 31.88 / .4732 & 46.32 / .2416 & 16 (2nd best at 16 NFE) \\
    \textsc{Block-AR} (ours \textsc{H-MI-Block}) & --- & 1.69 / .8796 & 13.88 / .6401 & 30.22 / .4174 & 43.83 / .2716 & 16 \\
    \textsc{SDTT} \citep{deschenaux2025sdtt} & 0.13 / .9743 & 1.77 / .8927 & 7.13 / .7472 & 12.73 / .6399 & 16.08 / .5728 & $>16$ (unreached) \\
    \textsc{Di4C} \citep{hayakawa2025di4c} & 1.95 / .9270 & 7.67 / .7898 & 23.47 / .5458 & 36.30 / .3553 & 45.21 / .2566 & 16 \\
    \textsc{ReDi} \citep{yoo2025redi} & 0.10 / .9824 & 3.84 / .8597 & 16.52 / .6206 & 27.62 / .4372 & 34.93 / .3555 & $>16$ (unreached) \\
    \textsc{PairFlow-Native} \citep{park2025pairflow} & 0.10 / .9835 & 3.55 / .8765 & 20.74 / .5796 & \textbf{38.51} / \textbf{.3252} & \textbf{49.72} / \textbf{.2086} & 16 (81.03 ms; \textbf{15.5$\times$}) \\
    \textsc{PSD/LSD-Distill} \citep{potaptchik2026dfm} & 0.18 / .9701 & 4.95 / .8410 & 20.46 / .5974 & 35.81 / .3671 & 45.43 / .2516 & 16 \\
    \textsc{FlowMap-GRPO-Fix} (Best-Hit, online) & 11.38 / .5980 & 20.25 / .5160 & 32.31 / \textbf{.4213} & 36.00 / .3896 & 36.25 / .3903 & $>16$ (hit unreached) \\
    \textsc{Teacher-128} (direct / 128-step) & 0.02 / .9915 & 0.62 / .9498 & 9.52 / .7575 & 29.05 / .4536 & 43.60 / .2688 & 16 (128-step: 53.37 / .1712) \\
    \bottomrule
  \end{tabular}}
\end{table}

\begin{figure}[!htbp]
  \centering
  \includegraphics[width=\linewidth]{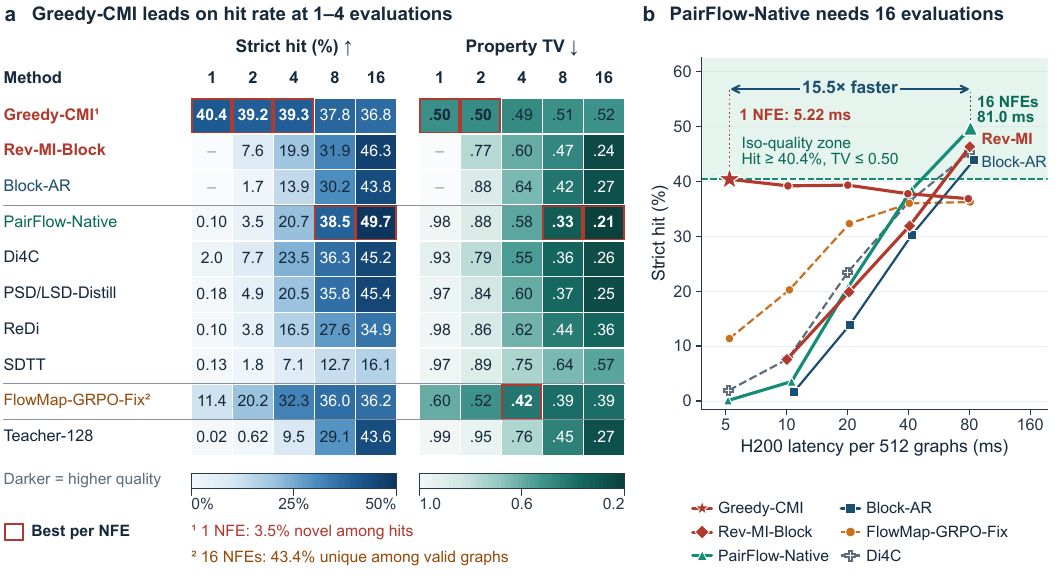}
  \caption{\textbf{One-step \textsc{Greedy-CMI} sets a high hit target, with limited novelty.}
(a) Columns count network function evaluations (NFEs). Darker cells indicate better three-seed means within each metric, outlines mark the best result per column, and dashes indicate untested combinations.
(b) Each line connects tested budgets for a selected method. Shading marks the hit criterion alone. The first tested \textsc{PairFlow-Native} point meeting both hit $\ge40.38\%$ and property TV $\le0.5037$ takes 81.03 ms versus 5.22 ms for 512 graphs on the same idle H200.}
  \label{fig:qm9}
\end{figure}

\paragraph{Results (Table~\ref{tab:qm9}, Figure~\ref{fig:qm9}).}
At \textbf{1--2 NFEs}, \textsc{Greedy-CMI} is the sole Pareto non-dominated method on $(\text{Hit}, \TV)$, achieving $40.38\%$ one-step strict hit (compared with $1.95\%$ for \textsc{Di4C} and $11.38\%$ for online \textsc{FlowMap-GRPO-Fix}) and ranking first among all offline methods on validity ($50.62\%$--$52.88\%$) across 1--4 NFEs. Among competitors reaching the joint target, the first tested match occurs at \textbf{16 NFEs} for \textsc{Greedy-CMI}'s one-step hit and $\TV$ simultaneously (\textbf{$15.5\times$} true iso-quality H200 speedup: $5.22\text{ ms}$ vs.\ $81.03\text{ ms}$ for 16-step \textsc{PairFlow-Native}; same-NFE latencies match within $7\%$--$11\%$). \emph{Honest trade-offs:} one-step \textsc{Greedy-CMI} exhibits lower valid uniqueness ($56.84\%$) and hit novelty ($3.54\%$ vs.\ $20.86\%$ for \textsc{Teacher-128}, yielding 85 distinct novel hits across the three pools vs.\ 93 for \textsc{GRPO-Fix}), while \textsc{FlowMap-GRPO-Fix} attains high raw validity at 16 NFEs ($95.8\%$) by collapsing uniqueness to $43.35\%$ and entropy ratio to $25.3\%$. At 8--16 NFEs, multi-step \textsc{PairFlow-Native} ($38.51\% / 49.72\%$) and \textsc{Rev-MI-Block} ($46.32\%$ at 16 NFEs, beating \textsc{Di4C}, \textsc{PSD/LSD-Distill}, \textsc{ReDi}, and \textsc{SDTT}) overtake 1-step coupling (blind \textsc{H-MI-Block} reduces $K=8$ within-block atom--bond incidences by $78\%$, from $7.64$ random to $1.67$).

\subsection{Cross-Domain High-Dimensional Benchmarks (\textsc{Graph64} and Real \textsc{ViennaRNA} \textsc{xpt 68 nt})}
\label{sec:exp-high}
\paragraph{Setup.} We evaluate two complementary high-dimensional strong-coupling domains ($8.5\text{M}$ Transformer, $32{,}768$ oracle budget, 3 held-out seeds $\{29,41,53\}$):
(1) \textbf{\textsc{Graph64}} ($L=64, K=3$, 108 base edges + 6 cross-chords + global color balance $n_c\in[19,24]$; 5-seed primary topology \textsc{G0} plus three new topologies \textsc{G1} bipartite, \textsc{G2} 25-triangle non-bipartite, and \textsc{G3} 6-triangle irregular at seed 29);
(2) \textbf{Real \textsc{xpt 68 nt} Purine Riboswitch} \citep{batey2004purine,kalvari2021rfam} (RF00167 / PDB \texttt{1Y27} pos.\ 185--252; $L=68, K=4$, 20 base pairs) folded by native \textsc{ViennaRNA 2.7.2} \citep{lorenz2011viennarna} (strict hit: exact unconstrained MFE match $d_{\text{BP}}=0$, $\text{NED}\le 0.15$, $\text{GC}\in[0.40,0.60]$; WC prior raw hit $2.24\%$; independent marginal projection \textbf{0/2,048} hits).

\begin{table}[t!]
  \centering
  \caption{\textbf{Cross-domain 3-seed iso-NFE comparison on \textsc{Graph64 G0} and real \textsc{xpt 68 nt} (Strict Hit \% / $\TV_{\text{prop}}\downarrow$).} \textsc{Rev-MI-Block} wins \textbf{120/120} Holm tests at 4--8 NFEs vs.\ all five parallel/distilled flows (\textsc{SDTT}, \textsc{Di4C}, \textsc{ReDi}, \textsc{PSD/LSD-Distill}, \textsc{Offline-FM}). \textsc{PairFlow-Native} is single-seed ($s=29$).}
  \label{tab:cross-domain}
  \resizebox{\linewidth}{!}{%
  \begin{tabular}{lcccc}
    \toprule
    Offline Method (zero extra oracle calls) & \textsc{Graph64} 4 NFE & \textsc{Graph64} 8 NFE & \textsc{xpt 68 nt} 4 NFE & \textsc{xpt 68 nt} 8 NFE \\
    \midrule
    \textbf{\textsc{Rev-MI-Block} (Ours, blind \textsc{H-MI-Block})} & \textbf{17.76 / .5975} & \textbf{24.93 / .5257} & 21.13 / .5240 & 21.27 / .5225 \\
    \textbf{\textsc{Block-AR} (sharing our blind \textsc{H-MI-Block})} & 1.53 / .9485 & 17.50 / .6571 & \textbf{27.44 / .4608} & \textbf{29.87 / .4366} \\
    \textsc{SDTT} \citep{deschenaux2025sdtt} & 4.57 / .7700 & 7.39 / .7127 & 0.52 / .9707 & 1.33 / .9176 \\
    \textsc{Di4C} \citep{hayakawa2025di4c} & 6.79 / .7803 & 15.61 / .6269 & 0.37 / .9884 & 2.41 / .9381 \\
    \textsc{ReDi} \citep{yoo2025redi} & 4.18 / .8213 & 10.19 / .6732 & 0.39 / .9846 & 2.59 / .9053 \\
    \textsc{PSD/LSD-Distill} \citep{potaptchik2026dfm} & 5.16 / .8301 & 13.38 / .6478 & 0.20 / .9916 & 1.92 / .9451 \\
    \textsc{Offline-FM} (independent source) & 3.66 / .8950 & 16.00 / .6273 & 0.05 / .9971 & 1.45 / .9560 \\
    \textsc{Teacher-128} (direct / 128-step ref.) & 2.69 / .9228 & 18.70 / .6144 & 0.07 / .9974 & 1.92 / .9537 \\
    \midrule
    \textsc{PairFlow-Native} ($s=29$ only; 16 NFE \textsc{G0}: 42.29\%) & 8.54 / .8001 & 26.51 / .5100 & 0.44 / .9904 & 3.03 / .9203 \\
    \bottomrule
  \end{tabular}}
\end{table}

\begin{figure}[!htbp]
  \centering
  \includegraphics[width=\linewidth]{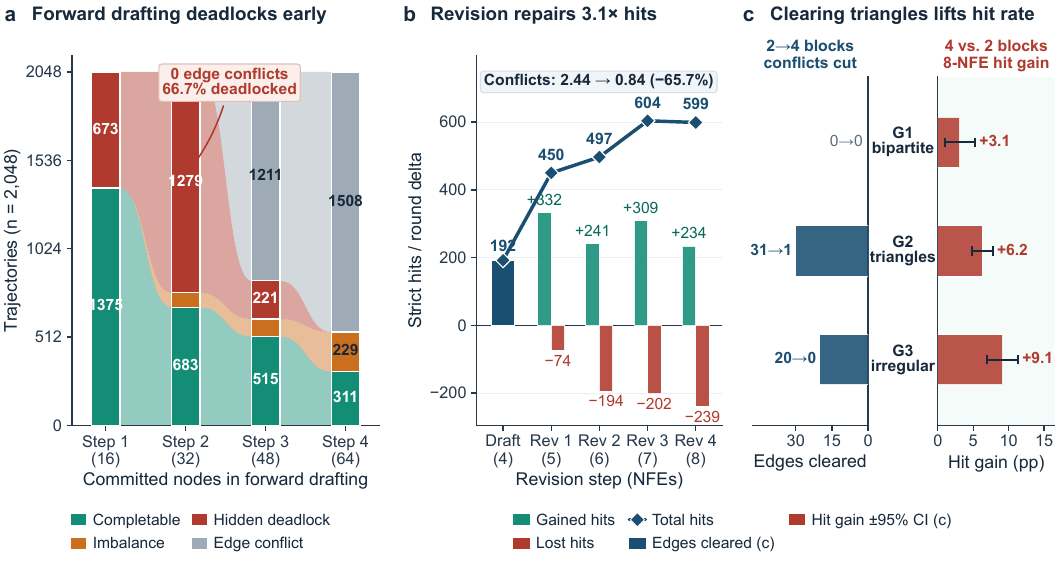}
  \caption{\textbf{Mechanistic diagnosis of block drafting, bidirectional revision, and non-bipartite granularity on \textsc{Graph64}.}
(a) Exact constraint-completion alluvial flow over 2,048 4-step forward trajectories: after Step 2 (32 nodes), $0/2{,}048$ prefixes have committed-edge conflicts yet $66.7\%$ ($1{,}279$ hidden 1-hop deadlocks $+86$ global imbalances) are already uncompletable.
(b) Stepwise revision waterfall for 8-NFE \textsc{Rev-MI-Block} ($4$ draft $+4$ revision steps): revision lifts strict hits $3.1\times$ ($192\to 599$) and cuts mean conflicts $65.7\%$ ($2.44\to 0.84$), while exposing Rev-4 gain/loss saturation ($+234$ vs.\ $-239$).
(c) Back-to-back butterfly chart on topologies \textsc{G1--G3}: refining from 2 to 4 blocks eliminates within-block triangle conflicts ($31\to 1$, $20\to 0$) on the left and drives significant paired 8-NFE strict-hit gains ($\pm 95\%$ bootstrap CI) on the right.}
  \label{fig:cross-bayes}
\end{figure}

\begin{figure}[!htbp]
  \centering
  \includegraphics[width=\linewidth]{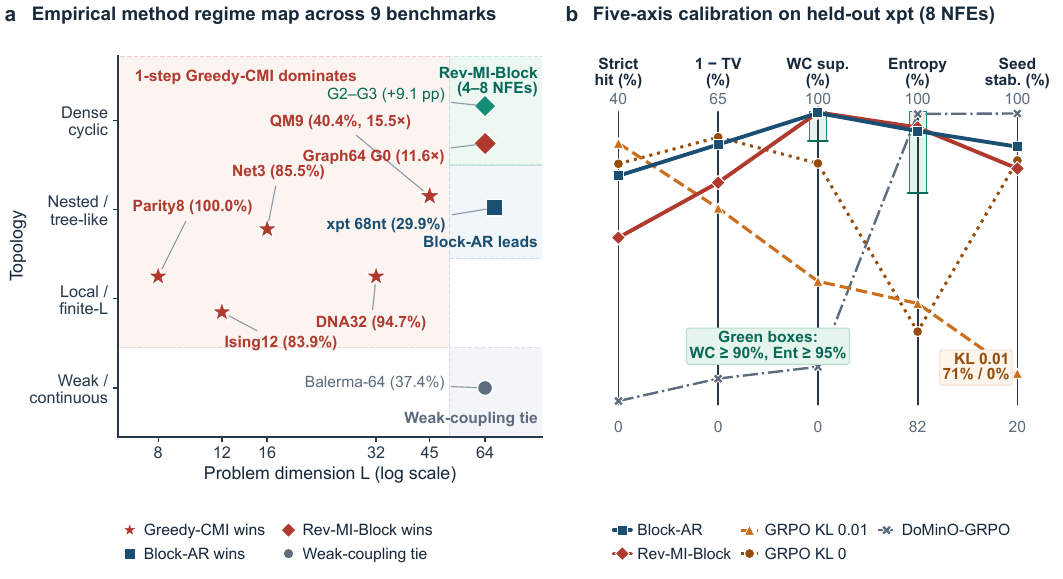}
  \caption{\textbf{Empirical method regime map across nine benchmarks and five-axis calibration trade-off on \textsc{xpt}.}
(a) Two-dimensional phase map plotting all nine frozen benchmarks ($10.11\text{M}$ audited endpoints) by problem dimension $L$ and dependency topology: fixed-order \textsc{Greedy-CMI} dominates $L\le 45$ at 1--4 NFEs, \textsc{Block-AR} leads on nested \textsc{xpt 68 nt}, \textsc{Rev-MI-Block} leads on cyclic \textsc{Graph64} at 4--8 NFEs, and \textsc{Balerma-64} marks the weak-coupling boundary.
(b) Five-axis parallel coordinates on held-out \textsc{xpt} seeds $\{41,53\}$ at 8 NFEs: only \textsc{Block-AR} and \textsc{Rev-MI-Block} stay inside both pre-registered green calibration bands (WC $\ge 90\%$, entropy $\ge 95\%$) with high cross-seed stability, whereas online \textsc{FlowMap-GRPO-Fix} collapses on support, entropy, or seed stability ($71.4\% / 0.0\%$).}
  \label{fig:calibration}
\end{figure}

\paragraph{Key Empirical Findings (Table~\ref{tab:cross-domain}, Figures~\ref{fig:cross-bayes}, \ref{fig:calibration}, and~\ref{fig:bayes-cross}).}
\begin{enumerate}[leftmargin=1.5em,itemsep=1pt]
  \item \textbf{Blind Structure Discovery and 120/120 Wins vs.\ Parallel/Distilled Flows.} Without structure input, \textsc{H-MI-Block} finds \textbf{0/114} within-block edges across $15/15$ \textsc{Graph64} pools ($0.36\text{ s}$ CPU) and \textbf{0/20} stem pairs across $9/9$ \textsc{xpt} pools (Figure~\ref{fig:overview}a--b). On \textsc{xpt}, Proposition~\ref{prop:bayes-rna} is verified to $0.10$ pp ($512$-step base $95.51\%$ vs.\ exact $95.41\%$, Figure~\ref{fig:bayes-cross}a), explaining why \textsc{SDTT} ($0.52\% / 1.33\%$), \textsc{Di4C} ($0.37\% / 2.41\%$), \textsc{ReDi} ($0.39\% / 2.59\%$), and \textsc{PSD/LSD-Distill} ($0.20\% / 1.92\%$) all collapse at 4--8 NFEs (Figure~\ref{fig:bayes-cross}b--c), whereas \textsc{Rev-MI-Block} reaches $98.42\%$ and $99.76\%$ WC compatibility at 2 and 4 steps, or $98.55\%$ and $99.79\%$ when wobble pairs are included ($21.13\% / 21.27\%$ strict hit, $100\%$ OOD novelty, $99.0\%$ entropy ratio). Across both domains, \textsc{Rev-MI-Block} wins \textbf{120/120} Holm tests vs.\ all five parallel/distilled baselines at 4--8 NFEs (same-NFE A800 latency matches \textsc{PSD/LSD-Distill} and \textsc{Offline-FM} within $2\%$).
  \item \textbf{Causal Ablations and Non-Bipartite Granularity.} Across five seeds on \textsc{Graph64 G0} (8 NFEs, Figure~\ref{fig:graph-ablation}a), all three components contribute significantly: blind \textsc{H-MI-Block} ($+10.30$ pp, $p=0.0022$), \textsc{Greedy-CMI} coupling ($+14.55$ pp, $p=0.00027$), and bidirectional revision ($+5.05$ pp, $p=0.0324$); on \textsc{xpt}, all $9/9$ ablations pass ($+6.84$--$+13.48$ pp, $+4.69$--$+23.73$ pp, $+7.81$--$+22.66$ pp even when all variants exceed $99.6\%$ compatibility). On non-bipartite graphs \textsc{G2} (25 triangles) and \textsc{G3} (6 triangles), moving from $K=2$ to $K=4$ slashes within-block edges ($31\to 1$ and $20\to 0$), making 4-block revision significantly outperform 2-block revision on $2/2$ non-bipartite topologies (Figure~\ref{fig:cross-bayes}c, $+20.07$ pp valid / $+6.25$ pp hit on \textsc{G2}; $+10.99$ pp valid / $+9.13$ pp hit on \textsc{G3}).
  \item \textbf{Topological Split with \textsc{Block-AR} and 16-NFE \textsc{PairFlow-Native}.} Sharing our exact blind \textsc{H-MI-Block} order, clean-prefix \textsc{Block-AR} collapses on cyclic \textsc{Graph64} at 4 NFEs ($1.53\%$ vs.\ \textsc{Rev-MI-Block} $17.76\%$, losing $12/12$ tests to \textsc{SDTT}/\textsc{Di4C} due to irreversible prefix deadlocks shown in Figure~\ref{fig:cross-bayes}a), yet on tree-like nested \textsc{xpt} \textsc{Block-AR} beats \textsc{Rev-MI-Block} ($27.44\% / 29.87\%$ vs.\ $21.13\% / 21.27\%$, $99.64\%$ WC, $98.83\%$ entropy)---nearly matching 128-step \textsc{Teacher-128} ($30.99\%$) in 8 steps ($\sim 16\times$ near-iso-quality step reduction). At 16 NFEs on \textsc{G0}, \textsc{PairFlow-Native} ($42.29\%$, $s=29$) and \textsc{Block-AR} ($34.21\%$) overtake \textsc{Rev-MI-Block} ($29.17\%$--$33.79\%$).
  \item \textbf{Online GRPO Reference Repair and Held-Out Pareto Frontier.} Repairing a reference-time extrapolation bug ($t<1\to t=1$) in multi-step GRPO gives a peak strict hit of $3.27\%$ at 8 NFEs and $5.18\%$ at 16 NFEs on \textsc{Graph64 G0} (Figure~\ref{fig:graph-ablation}b), while on held-out \textsc{xpt} seeds $\{41,53\}$ (Figure~\ref{fig:calibration}b) pure \textsc{DoMinO-GRPO-Fix} fails ($0.51\%$), \textsc{FlowMap-GRPO-Fix} ($\KL=0.01$) shows extreme cross-seed instability ($71.44\%$ vs.\ $0.00\%$), and zero-KL \textsc{FlowMap-GRPO-Fix} beats \textsc{Rev-MI-Block} on raw 8-step hit ($32.91\%$ vs.\ $22.83\%$) at the cost of $8.9$--$16.5$ nats entropy loss, WC drift ($82.4\%$), and $9.77$ pp $4\to 16$ NFE decay (zero online configs satisfy $\ge 95\%$ entropy and $\ge 90\%$ WC). Separately, \textsc{ViennaRNA}'s structure-aware local search \texttt{RNAinverse} (mean $47.06$ internal folds/sequence) reaches $22.27\%$ ($57/256$) strict hits.
\end{enumerate}

\subsection{Five-Seed Low/Mid-Dim Calibration and Engineering Boundaries}
\label{sec:exp-low}
\paragraph{Five-Seed Calibration (\textsc{Parity8}, \textsc{Ising12}, \textsc{DNA32}, Native \textsc{EPANET} \textsc{Net3}).}
Table~\ref{tab:phaseB} and Figure~\ref{fig:calibration}a summarize the same five matched seeds $\{17,29,41,53,67\}$. \textsc{Greedy-CMI} wins 47 of 48 Holm-adjusted one-step comparisons against six baselines and all eight comparisons against \textsc{PairFlow} with the same trainer ($+18.9$ to $+86.3$ pp validity). Figure~\ref{fig:mask-bound}b includes unseen grids at 3, 6 and 16 NFEs. The 64-step teacher takes $40.9\times$--$56.9\times$ as long as the one-step model on the same A800 ($265.8$--$498.3$ ms versus $6.16$--$8.76$ ms per 1,024 draws). The one-step model improves both mean validity and TV on \textsc{Parity8} and \textsc{Net3}, but the teacher has higher validity on \textsc{Ising12} and \textsc{DNA32}. The ratios measure inference latency only. Alignment training is slower than for \textsc{PSD/LSD-Distill}.

\begin{table}[t!]
  \centering
  \caption{Five-seed one-step validity (\%) and posterior TV (exact for \textsc{Parity8}/\textsc{Ising12}, binned for \textsc{DNA32}/\textsc{Net3}). The final columns give the 64-step teacher and the A800 teacher-to-student latency ratio for 1,024 draws. The QAT comparison uses the separate five-seed coupling study.}
  \label{tab:phaseB}
  \resizebox{\linewidth}{!}{%
  \begin{tabular}{lccccccccc}
    \toprule
    Task ($L,K$) & \textbf{\textsc{Greedy-CMI}} & \textsc{DoMinO} & \textsc{FlowMap-GRPO} & \textsc{PSD/LSD} & \textsc{Offline-FM} & \textsc{PairFlow} (same tr.) & \textsc{QAT-Tree} & \textsc{Teacher-64} & \textbf{Latency ratio} \\
    \midrule
    \textsc{Parity8} (8,2) & \textbf{99.96 / .0002} & 53.3 / .514 & 55.9 / .705 & 50.4 / .500 & 51.1 / .500 & 50.6 / .500 & 100.0 / .000 & 98.9 / .010 & \textbf{40.9$\times$} (6.50 ms) \\
    \textsc{Ising12} (12,2) & \textbf{83.89 / .1193} & 61.6 / .864 & 91.4$^\dagger$ / .821 & 25.3 / .688 & 3.1 / .861 & 19.4 / .717 & 88.1 / .083 & 87.7 / .024 & \textbf{41.9$\times$} (6.57 ms) \\
    \textsc{DNA32} (32,4) & \textbf{94.69 / .0373} & 0.5 / .966 & 1.6 / .955 & 13.0 / .841 & 0.6 / .965 & 8.4 / .887 & 0.5 / .966 & 95.7 / .044 & \textbf{56.9$\times$} (8.76 ms) \\
    \textsc{Net3} (16,6) & \textbf{85.55 / .2261} & 31.2 / .686 & 84.6$^\dagger$ / .692 & 67.3 / .407 & 63.3 / .460 & 66.6 / .431 & 78.8 / .232 & 74.8 / .273 & \textbf{54.1$\times$} (6.16 ms) \\
    \bottomrule
  \end{tabular}}
  \vspace{-2pt}
  {\footnotesize $^\dagger$\textsc{FlowMap-GRPO} attains only $26.8\%$ diversity on \textsc{Ising12} and $60.0\%$ on \textsc{Net3}.}
\end{table}

\paragraph{Weak-Coupling Boundary (\textsc{Balerma-64}) and Raw-SMILES Limit (\textsc{ZINC-250k}).}
On a 64-pipe real gravity irrigation network (\textsc{Balerma-64}, native \textsc{EPANET 2.2} \citep{reca2006balerma}, 3 held-out seeds, Figure~\ref{fig:balerma} in Appendix~\ref{app:rna}), pre-training $\text{coarse\_tv}$ for \textsc{Greedy-CMI} ($0.1999$) nearly matched \textsc{Random-Order} ($0.2073$), accurately anticipating weak-coupling saturation: one-step \textsc{Greedy-CMI} ($37.43\%$ hit / $0.4097$ $\TV$) exceeded both online RL baselines ($5.21\%$--$11.65\%$) and was close to \textsc{PSD/LSD-Distill} ($37.70\%$ / $0.4044$ $\TV$; calibrated relative pressure threshold $-36.5\text{ psi}$, $2.15\%$ non-negative pressure, so no potable safety claim is made). On 247,804 raw-SMILES \textsc{ZINC-250k} ($L=72, K=49$), an 8.5M uniform base plateaued at $67.43\%$ RDKit validity below our $80\%$ gate due to bracket/ring syntax errors and halted before alignment.

\section{Related Work, Limitations, and Conclusion}
\label{sec:conclusion}

\paragraph{Related Work.}
Discrete diffusion and flow matching (\textsc{D3PM} \citep{austin2021d3pm}, \textsc{MDLM} \citep{sahoo2024mdlm}, \textsc{DFM} \citep{campbell2024dfm,gat2024dfm}, \textsc{DUO} \citep{sahoo2025duo}, \textsc{ReMDM} \citep{wang2025remdm}) and discrete graph generators (\textsc{DiGress} \citep{vignac2023digress}, \textsc{DeFoG} \citep{qin2025defog}) motivate few-step acceleration via progressive self-distillation (\textsc{SDTT} \citep{deschenaux2025sdtt}), dimensional-correlation distillation (\textsc{Di4C} \citep{hayakawa2025di4c}), flow maps \citep{roos2026categorical,potaptchik2026dfm}, and source--target coupling (\textsc{ReDi} \citep{yoo2025redi}, \textsc{PairFlow} \citep{park2025pairflow}, \textsc{Coupling Models} \citep{peng2026coupling}, \textsc{Reward Transport} \citep{guo2026rewardtransport}, \textsc{QAT-FM} \citep{lin2026qatfm}). Black-box reward alignment spans fine-tuning (\textsc{DRAKES} \citep{wang2025drakes}) and policy optimization (\textsc{DoMinO} \citep{su2026domino}, \textsc{Flow-Map GRPO} \citep{li2026flowmapgrpo}, \textsc{FlowMap-OPD} \citep{li2026flowmapopd}), while \citet{yoo2026infinitemask} and \citet{ahmed2026latentkernel} analyze absorbing-mask bottlenecks. Our work contributes the finite-support Zero-TC bound, the causal Routing-Complexity Paradox with fixed-input \emph{Projected $\text{coarse\_tv}$}, blind \textsc{H-MI-Block} decomposition, and an audited 9-benchmark empirical evaluation against \textsc{SDTT}, \textsc{Di4C}, \textsc{ReDi}, \textsc{PairFlow-Native}, \textsc{Block-AR}, and reference-repaired GRPO.

\paragraph{Limitations.}
(1) \emph{Scope of Projected $\text{coarse\_tv}$:} Its routing repair is verified across 36 \textsc{QM9} models ($r=0.969$; $r=0.990$ on 12 prespecified fits, $p=0.063$ vs.\ $\TC_{\text{full}}$); absolute $\TV$ prediction requires linear calibration (MAE $0.041$), and cross-benchmark routing generalization remains future work.
(2) \emph{One-step novelty vs.\ multi-step diversity:} On \textsc{QM9}, one-step \textsc{Greedy-CMI} achieves $40.38\%$ hit at $56.84\%$ valid uniqueness and $3.54\%$ hit novelty (vs.\ $20.86\%$ for \textsc{Teacher-128}), reflecting partial pool memorization; multi-step \textsc{PairFlow-Native} and \textsc{Rev-MI-Block} recover higher novelty at 16 NFEs.
(3) \emph{Regime-dependent method ranking:} No single method dominates every topology and NFE budget: \textsc{H-MI-Block + Block-AR} beats \textsc{Rev-MI-Block} on tree-like \textsc{xpt}, \textsc{PairFlow-Native} wins 8--16 NFEs on \textsc{QM9} and 16 NFEs on \textsc{Graph64}, and zero-KL online \textsc{FlowMap-GRPO-Fix} achieves higher raw \textsc{xpt} hit while sacrificing entropy, WC support, and cross-NFE stability.
(4) \emph{Additional boundaries:} \textsc{xpt} covers a single riboswitch (on 12 \textsc{xpt} cells, $\TV_{\text{prop}}\equiv 0.7353-\text{Hit}$ algebraically); \textsc{Rev-MI-Block} does not guarantee exact posterior detailed balance; \textsc{QM9} online seed 53 ($\KL=0.03$) incurred $2{,}944$ discarded physical calls after an RDKit subprocess crash (171/171 prefix steps matched, explicitly disclosed).

\paragraph{Conclusion.}
Near-zero full-resolution conditional total correlation---and even low latent-prefix error---does not guarantee few-step neural learnability. By proving finite-support Zero-TC triviality, uncovering the causal Routing-Complexity Paradox, introducing fixed-input \emph{Projected $\text{coarse\_tv}$}, and validating MI-guided fixed-order coupling (\textsc{Greedy-CMI}) alongside blind \textsc{H-MI-Block} decomposition against mainstream baselines across nine benchmarks, this work provides a rigorous mechanistic foundation for few-step discrete alignment.

\bibliographystyle{plainnat}
\bibliography{references}

\clearpage
\appendix
\setcounter{figure}{0}
\renewcommand{\thefigure}{A\arabic{figure}}
\renewcommand{\theHfigure}{appendix.\arabic{figure}}

\section{Empirical Method Regime Map}
\label{app:regime}

\begin{table}[ht]
  \centering
  \caption{\textbf{Empirical Method Regime Map} synthesized across all nine benchmarks ($10.11\text{M}$ independently reverse-audited endpoints).}
  \label{tab:regime-map}
  \resizebox{\linewidth}{!}{%
  \begin{tabular}{llll}
    \toprule
    Problem Regime & Benchmarks & Recommended Method & Audited Evidence \& Trade-Off \\
    \midrule
    Low/mid-dim 1-step strong coupling & \textsc{Parity8}, \textsc{Ising12}, \textsc{DNA32}, \textsc{Net3} & \textbf{\textsc{Greedy-CMI + RollAnchor}} & 47/48 Holm wins; $40.9\times$--$56.9\times$ latency ratio \\
    Standard molecular graphs, 1--4 NFEs & \textsc{QM9} ($L=45, K=5$) & \textbf{\textsc{Greedy-CMI}} & $40.38\%$ 1-step hit; $15.5\times$ iso-quality H200 speedup (3.5\% hit novelty) \\
    High-dim weak coupling ($\Delta\text{coarse\_tv}\approx 0$) & \textsc{Balerma-64} (\textsc{EPANET 2.2}) & \textsc{Greedy-CMI} $\approx$ \textsc{PSD/LSD} & $37.43\%$ vs.\ $37.70\%$ ($59.3\times$ latency vs.\ 64-step); relative pressure \\
    High-dim cyclic frustrated, 4--8 NFEs & \textsc{Graph64 G0} & \textbf{\textsc{Rev-MI-Block}} & Four evaluations, $11.6\times$ \textsc{Block-AR} at 4 NFE \\
    High-dim tree/nested, 4--8 NFEs & \textsc{xpt 68 nt} (\textsc{ViennaRNA}) & \textbf{\textsc{H-MI-Block + Block-AR}} & $29.87\%$ vs.\ $21.27\%$ \textsc{Rev-MI-Block} ($99.6\%$ WC, $98.8\%$ entropy) \\
    Moderate NFE (8--16 steps, offline) & \textsc{QM9} (8--16), \textsc{Graph64} (16) & \textsc{PairFlow-Native} / \textsc{Rev-MI-Block} & \textsc{QM9} 16 NFE: $49.72\%$ / $46.32\%$; \textsc{G0} 16 NFE: $42.29\%$ \\
    Online smooth reward (relaxed prior) & \textsc{xpt 68 nt} (held-out) & Zero-KL \textsc{FlowMap-GRPO-Fix} & $32.91\%$ 8-step hit, but $-12.7$ nats entropy, $82\%$ WC, $9.8$ pp decay \\
    Parallel / distilled flows (\textsc{SDTT}, \textsc{Di4C}, \textsc{ReDi}) & \textsc{Graph64}, \textsc{xpt} (4--8 NFE) & Limited by Prop.~\ref{prop:bayes-rna} & $0/120$ wins vs.\ \textsc{Rev-MI-Block}; $0.37\%$--$2.59\%$ on \textsc{xpt} \\
    \bottomrule
  \end{tabular}}
\end{table}

\section{Complete Theoretical Proofs and Absorbing-Mask Lower Bound}
\label{app:proofs}

\subsection{Proof of Proposition~\ref{prop:zero-tc} (Finite-Support Zero-TC Triviality)}
\begin{proof}
Let $\mathcal{S} = \{y^{(1)},\dots,y^{(S)}\}$ be ordered lexicographically under $\pi$ with positive weights $w_1,\dots,w_S$ ($\sum_j w_j = 1$) and cumulative sums $F_k = \sum_{j=1}^k w_j$. Mapping $X_0 \sim \Unif(\mathcal{Y})$ via its $m$-digit $\pi$-prefix produces a uniform cell index $u \in \{0,\dots,B-1\}$ with interval $I_u = [u/B,(u+1)/B)$. Each interior jump $F_k$ ($k \in \{1,\dots,S-1\}$) falls strictly inside at most one cell $I_u$, so at most $S-1$ cells split multiple atoms; every remaining cell lies inside a single atom interval, yielding deterministic $Y$ given $X_0$ ($\TC = 0$). In any split cell $x$, since $H(Y \mid X_0=x) \ge \max_i H(Y_i \mid X_0=x)$ and $H(Y_i \mid X_0=x) \le \ln K$, we have $\TC_\pi(Y \mid X_0=x) \le (L-1)\ln K$. Averaging across all $B$ cells yields~\eqref{eq:zero-tc-bound}.
\end{proof}

\subsection{Proof of Proposition~\ref{prop:proj-coarse-tv} (Fixed-Input Finite-Resolution Projection)}
\begin{proof}
Let $q(y \mid z) = \prod_{j=1}^L q_j(y_j \mid z)$ be any factorized predictor measurable with respect to the fixed input subset $X_S = z$. Minimizing the expected cross-entropy $\E_{X_S, Y}[-\log q(Y \mid X_S)] = \sum_{j=1}^L \E_{X_S}[H(p_\gamma(Y_j \mid X_S)) + \KL(p_\gamma(Y_j \mid X_S) \,\|\, q_j(\cdot \mid X_S))]$ uniquely sets $q_j^*(y_j \mid z) = p_\gamma(Y_j = y_j \mid X_S = z)$ and achieves minimum value $\mathcal{L}^*_{\mathrm{CE}}(X_S) = \sum_{j=1}^L H(Y_j \mid X_S)$. By the law of total probability over $p = \mathcal{R}(X_0)$ and the conditional independence assumption $Y \perp X_S \mid p$,
\[
  q_j^*(y_j \mid z) = \sum_p \Prb(p \mid X_S = z)\, p_\gamma(Y_j = y_j \mid p, X_S = z) = \sum_p \Prb(p \mid X_S = z)\,\mu_{p,j}(y_j) = \widetilde{\mu}_{z,j}(y_j),
\]
establishing~\eqref{eq:proj-mu}. Statement (i) follows immediately because deterministic coordinate ordering makes $p$ a deterministic function of $X_S$, so $\Prb(p \mid X_S=z) \in \{0,1\}$ and $\widetilde{\mu}_{z,j} = \mu_{p,j}$. For Statement (ii), the same coordinate-wise optimization given the full path $p$ attains $\mathcal{L}^*_{\mathrm{CE}}(p) = \sum_{j=1}^L H(Y_j \mid p) = \sum_{j=1}^L H(Y_j \mid p, X_S)$ (again using $Y \perp X_S \mid p$). Subtracting yields
\[
  \mathcal{L}^*_{\mathrm{CE}}(X_S) - \mathcal{L}^*_{\mathrm{CE}}(p)
  = \sum_{j=1}^L \bigl[H(Y_j \mid X_S) - H(Y_j \mid p, X_S)\bigr]
  = \sum_{j=1}^L I(Y_j;\, p \mid X_S)
  = \E_{p, X_S}\!\left[\KL\!\left(\prod_{j=1}^L \mu_{p,j} \,\Big\|\, \prod_{j=1}^L \widetilde{\mu}_{X_S,j}\right)\right] \ge 0,
\]
with strict positivity whenever $\mu_{p,j} \neq \widetilde{\mu}_{z,j}$ on a positive-probability event $(p,z)$ by strict convexity of KL divergence. Finally, subtracting the analogous joint-entropy identity $H(Y \mid X_S) - H(Y \mid p) = H(Y \mid X_S) - H(Y \mid p, X_S) = I(Y;\, p \mid X_S)$ gives the exact decomposition
\[
  \TC(Y \mid X_S) - \TC(Y \mid p) = \sum_{j=1}^L I(Y_j;\, p \mid X_S) - I(Y;\, p \mid X_S),
\]
which is non-negative whenever $\TC(Y \mid p) = 0$ (since $\TC(Y \mid X_S) \ge 0$), yet can be strictly negative when synergistic joint dependence yields $I(Y;\, p \mid X_S) > \sum_{j=1}^L I(Y_j;\, p \mid X_S)$ (as verified by elementary two-bit XOR-mixture counterexamples).
\end{proof}

\subsection{Exact Two-State Markov Recurrence for Proposition~\ref{prop:bayes-rna}}
Consider an isolated uniform Watson--Crick pair $(Y_0, Y_1 = \bar{Y}_0)$ observed through uniform noise at retention $s_k = \max(k/N, 0.02)$ with $a = s_k + (1-s_k)/4$ and $b = (1-s_k)/4$.
\begin{itemize}[leftmargin=1.5em,itemsep=1pt]
  \item \textbf{Agreeing state} ($x_1 = \bar{x}_0$): $Z_1 = a^2+3b^2$, $q_{\text{stay}} = (1-\lambda)+\lambda a^2/Z_1$, $q_{\text{other}} = \lambda b^2/Z_1$, giving $p_{\text{aa}} = q_{\text{stay}}^2 + 3q_{\text{other}}^2$.
  \item \textbf{Disagreeing state} ($x_1 \neq \bar{x}_0$): $Z_2 = 2ab+2b^2$, $r_0 = (1-\lambda)+\lambda ab/Z_2$, $r_1 = \lambda ab/Z_2$, $r_2 = \lambda b^2/Z_2$, giving $p_{\text{da}} = 2r_0 r_1 + 2r_2^2$.
\end{itemize}
Iterating $p_{\text{agree}}(k+1) = p_{\text{agree}}(k) p_{\text{aa}} + (1 - p_{\text{agree}}(k)) p_{\text{da}}$ from $p_{\text{agree}}(0)=1/4$ to $k=N-1$ matches exact 16-state enumeration to $<3.7\times 10^{-15}$ and raises $p_{\text{pair}}$ to the $P=20$ power.

\subsection{Absorbing-Mask Structural Upper Bound on Parity}
\begin{figure}[!htbp]
  \centering
  \includegraphics[width=\linewidth]{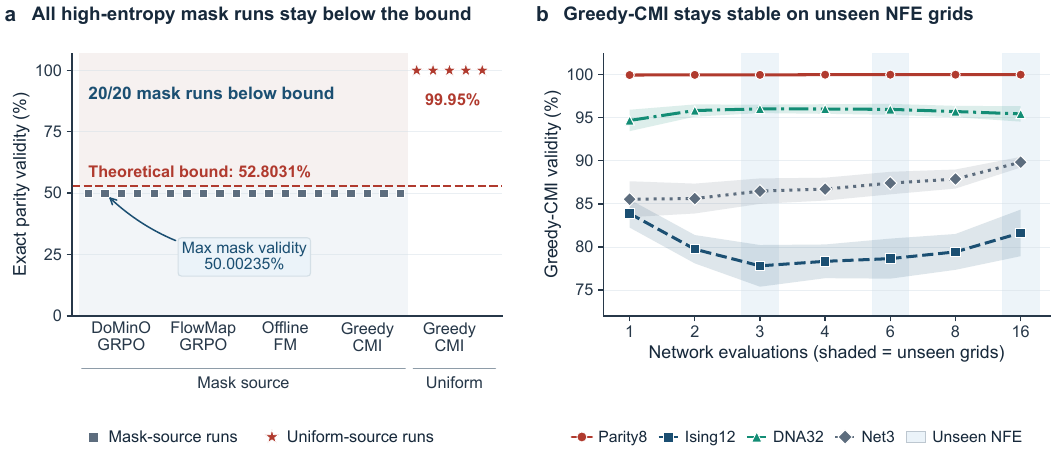}
  \caption{\textbf{A uniform source avoids the factorized mask limit.}
(a) Every marker is an exact one-step parity probability. Five seeds per method yield 20 high-entropy mask runs. The dashed line is the $52.8031\%$ bound at $\alpha=0.70$.
(b) \textsc{Greedy-CMI} validity is the mean across five seeds, with one sample standard deviation in either direction. Shading identifies unseen grids. The evaluation counts are categorical and the vertical axis is expanded.}
  \label{fig:mask-bound}
\end{figure}

\begin{proposition}[One-Step Absorbing-Mask Ceiling on Parity]
\label{prop:mask-bound}
For any one-step factorized binary distribution $q(y)=\prod_{i=1}^L q_i(y_i)$ from deterministic mask $X_0=\texttt{[MASK]}^L$ with entropy $H(q) \ge \alpha(L-1)\ln 2$, maximum even-parity validity satisfies $V_{\max}(\alpha) = \tfrac{1}{2}[1 + (1 - 2h_2^{-1}(\alpha(L-1)\ln 2 / L))^L]$, equal to \textbf{$52.8031\%$} on \textsc{Parity8} at $\alpha=0.70$.
\end{proposition}
Across $20/20$ high-entropy absorbing-mask runs (Figure~\ref{fig:mask-bound}), the highest exact validity is $50.00235\% < 52.8031\%$, while uniform-source \textsc{Greedy-CMI} achieves $99.946\%$.

\section{Algorithms and Architecture Specifications}
\label{app:alg}

\begin{algorithm}[ht]
  \caption{Blind \textsc{H-MI-Block} Partitioning and \textsc{Rev-MI-Block} Training}
  \label{alg:rev-hiblock}
  \begin{algorithmic}[1]
    \Require Reward-tilted offline pool $\hat{p}^* = \{(y^{(n)}, w_n)\}_{n=1}^N$, $\ESS$, depth $d$, frozen base Transformer $f_\theta$.
    \State Compute Miller--Madow MI matrix $M_{ij} = \max(0, \widehat{\MI}_{\hat{p}^*}(Y_i;Y_j) - (K_i-1)(K_j-1)/(2\ESS))$.
    \State Recursively bipartition $\{1,\dots,L\}$ to depth $d$ minimizing within-block MI via degree-sorted assignment plus improving swaps; record leaf order $\pi_{\text{hier}}$ and blocks $\{B_1,\dots,B_{2^d}\}$.
    \State Construct fixed-order lexicographic quantile coupling $\gamma_{\text{CMI}}(X_0, Y)$ under $\pi_{\text{hier}}$ (zero adaptive routing).
    \For{step $= 1, \dots, T$}
      \State Sample minibatch $(X_0, Y) \sim \gamma_{\text{CMI}}$; split half forward-draft ($s<t$) and half reverse-revision ($s>t$).
      \State \textbf{Forward draft ($s<t$):} Commit $B_{<k}$ to clean $Y_{B_{<k}}$; keep $B_{\ge k}$ at $X_0$; cross-entropy on $B_k$.
      \State \textbf{Bidirectional revision ($s>t$):} Sample granularity $K_{\text{rev}}\in\{2,4\}$ and block $b$; re-noise $B_b$ to $X_0$ while keeping $Y_{-B_b}$ clean; encode $(K_{\text{rev}}, b)$ in $(s>t)$; cross-entropy on $B_b$.
      \State Update $\theta$ with AdamW (zero additional parameters).
    \EndFor
  \end{algorithmic}
\end{algorithm}

\paragraph{Model and Training Specifications.}
Low/mid-dimensional tasks use a 4-layer dual-time Transformer ($d=128$, 4 heads, $0.8\text{M}$--$2.7\text{M}$ params, 800 updates, batch 128). High-dimensional tasks (\textsc{QM9}, \textsc{Graph64 G0--G3}, \textsc{Balerma-64}, \textsc{xpt 68 nt}, \textsc{ZINC-250k}) use an 8-layer dual-time Transformer ($d=256$, 8 heads, FFN $1024$, $8.5\text{M}$ params, 40k-step uniform base, 2,000 alignment updates; 1,200 on \textsc{Balerma-64}). \textsc{SDTT} runs 1,000 teacher steps + 1,000 progressive step-halving student steps ($128\to\dots\to 1$); \textsc{Di4C} adds a 16-code discrete mixture latent ($<0.2\%$ params) trained for 1,000 teacher + 1,000 correlation-distillation steps.

\section{Low/Mid-Dim \texorpdfstring{$\text{coarse\_tv}$}{coarse\_tv}, \textsc{DNA32} \texorpdfstring{$64\times$}{64x} Capacity, and Cross-NFE Stability}
\label{app:capacity}

\begin{table}[ht]
  \centering
  \caption{Left: Zero-training correlation with empirical 1-step $\TV$ across 165 fixed-order runs (\textsc{Ising12}/\textsc{DNA32}/\textsc{Net3}). Right: \textsc{DNA32} $64\times$ capacity scaling ($s=17$): bad zero-$\TC$ couplings stay at $0.20\%$--$0.29\%$ even at $7.66\text{M}$ params.}
  \resizebox{\linewidth}{!}{%
  \begin{tabular}{lcc|lcccc}
    \toprule
    Scope (165 fixed-order runs) & $\TC_{\text{full}}$ ($\rho/r$) & \textbf{$\text{coarse\_tv}$ ($\rho/r$)} & \textsc{DNA32} Coupling ($\TC<10^{-4}$) & $\text{coarse\_tv}$ & Tiny (0.12M) & Def.\ (2.7M) & Large (7.66M) \\
    \midrule
    \textsc{Ising12} ($n=55$) & 0.567 / 0.864 & \textbf{0.824 / 0.945} & \textbf{\textsc{Greedy-CMI}} & 0.0040 & 87.40\% & 94.43\% & \textbf{95.02\%} \\
    \textsc{DNA32} ($n=55$)   & 0.812 / 0.660 & \textbf{0.914 / 0.929} & \textbf{\textsc{MI-Order}} & 0.0031 & 89.45\% & 94.24\% & 94.53\% \\
    \textsc{Net3} ($n=55$)    & 0.249 / 0.258 & \textbf{0.844 / 0.844} & Random-1 (core in \#1) & 0.0140 & 69.43\% & 92.68\% & 92.19\% \\
    \textbf{Pooled (3 tasks)} & $-0.256/-0.242$ & \textbf{0.912 / 0.876} & \textsc{QAT-Tree} / Rand-3 & 0.339 / 0.260 & 0.20 / 0.39\% & 0.39 / 0.49\% & \textbf{0.20 / 0.20\%} \\
    \textbf{Task-centered}    & 0.438 / 0.085 & \textbf{0.912 / 0.918} & \textsc{Rew-RandTie} / Rand-2 & 0.523 / 0.525 & 0.20 / 0.20\% & 0.29 / 0.39\% & \textbf{0.29 / 0.29\%} \\
    \bottomrule
  \end{tabular}}
\end{table}

Figure~\ref{fig:mask-bound}b gives cross-NFE results from the five-seed benchmark, including the three unseen grids.

\section{\textsc{Graph64} Full Five-Seed, Deadlock Audit, Multi-Topology, and \texorpdfstring{\texttt{ref(t=1)}}{ref(t=1)} Sweep}
\label{app:graph}

\begin{table}[ht]
  \centering
  \caption{\textsc{Graph64 G0} five-seed summary ($\{17,29,41,53,67\}$, mean $\pm$ SD, pure stochastic endpoints).}
  \resizebox{\linewidth}{!}{%
  \begin{tabular}{lcccc}
    \toprule
    Method & 4 NFE (Valid / Hit / $\TV\downarrow$) & 8 NFE (Valid / Hit / $\TV\downarrow$) & 16 NFE (Valid / Hit / $\TV\downarrow$) & Ent.\ / Uniq.\ / OOD \\
    \midrule
    \textsc{DoMinO-GRPO} & $83.73\pm 1.91$ / $2.05\pm 0.43$ / .8031 & $96.00\pm 0.70$ / $3.27\pm 0.77$ / .7711 & $94.81\pm 0.54$ / $4.01\pm 0.71$ / .7554 & $\ge 99.75$ / 100 / 100 \\
    \textsc{FlowMap-GRPO} & $81.77\pm 0.92$ / $1.90\pm 0.23$ / .8110 & $93.94\pm 0.88$ / $2.66\pm 0.27$ / .7877 & $96.37\pm 0.73$ / $3.32\pm 0.44$ / .7765 & $\ge 99.81$ / 100 / 100 \\
    \textsc{PSD/LSD-Distill} & $22.96\pm 1.27$ / $5.12\pm 0.38$ / .8332 & $56.36\pm 1.25$ / $13.39\pm 0.97$ / .6468 & $80.15\pm 0.73$ / $19.46\pm 1.27$ / .5805 & $\ge 99.86$ / 100 / 100 \\
    \textsc{Offline-FM} & $11.64\pm 0.73$ / $3.56\pm 0.41$ / .8985 & $46.09\pm 1.79$ / $15.27\pm 1.10$ / .6352 & $72.50\pm 1.14$ / $25.50\pm 1.72$ / .5201 & $\ge 99.83$ / 100 / 100 \\
    \textsc{Rev-RandBlk} (abl.) & $1.66\pm 0.36$ / $0.38\pm 0.11$ / .9851 & $4.36\pm 1.13$ / $1.09\pm 0.53$ / .9586 & $18.34\pm 3.36$ / $6.08\pm 1.13$ / .8459 & $\ge 99.74$ / 100 / 100 \\
    \textsc{Rev-NoCoupl} (abl.) & $9.62\pm 2.28$ / $2.28\pm 1.00$ / .9219 & $36.16\pm 4.13$ / $11.40\pm 2.50$ / .7227 & $52.30\pm 5.78$ / $17.28\pm 3.53$ / .6435 & $\ge 99.37$ / 100 / 100 \\
    \textsc{Fwd-MI-Block} (abl.) & $49.08\pm 2.21$ / $13.96\pm 1.81$ / .6488 & $69.72\pm 2.94$ / $20.90\pm 3.22$ / .5680 & $76.41\pm 1.71$ / $23.33\pm 4.39$ / .5459 & $\ge 99.85$ / 100 / 100 \\
    \textbf{\textsc{Rev-MI-Block}} & \textbf{62.01$\pm$2.06 / 18.50$\pm$2.90 / .5901} & \textbf{79.53$\pm$2.30 / 25.95$\pm$3.42 / .5156} & \textbf{86.14$\pm$2.80 / 30.34$\pm$4.16 / .4717} & \textbf{$\ge$99.86 / 100 / 100} \\
    \textsc{Teacher-128} & --- & --- & $95.72\pm 0.35$ / $50.24\pm 2.45$ / .2727 & $99.87$ / 100 / 100 \\
    \bottomrule
  \end{tabular}}
\end{table}

\paragraph{Prefix Deadlock Audit.}
Exact backtracking on 2,048 4-step forward trajectories (\textsc{Fwd-MI-Block}) shows that after Step 2, all 2,048 prefixes have zero committed-edge conflicts, yet $1{,}279/2{,}048$ already force an uncommitted vertex to have zero legal colors (only 683 hit-completable). Reordering blocks by max cross-MI cuts Step-2 one-hop deadlocks by $88.35\%$ ($1{,}279\to 149$) and increases completable prefixes to 947, yet drops Step 3--4 completion conversion from $45.53\%$ to $30.20\%$, explaining why irreversible forward decoding struggles at 4 NFEs on cyclic graphs.

\begin{figure}[!htbp]
  \centering
  \includegraphics[width=\linewidth]{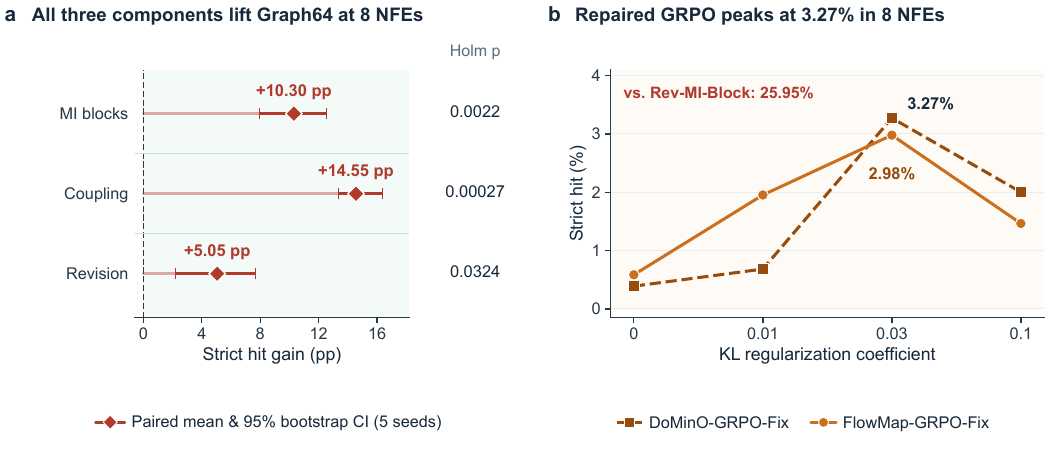}
  \caption{\textbf{MI-based blocks, coupling and revision each improve eight-evaluation hit rates on \textsc{Graph64 G0}.}
(a) These are distinct paired contrasts, so the gains do not add. Points are five-seed means with 95\% bootstrap intervals (10,000 resamples) and paired $t$-test $p$-values adjusted by Holm across the three hit contrasts. The revision contrast includes the training and inference schedule.
(b) The $t=1$ reference scan uses seed 29 at eight evaluations, with four categorical KL settings per method.}
  \label{fig:graph-ablation}
\end{figure}

\section{Detailed \textsc{xpt} Held-Out Online Table and \textsc{Balerma-64} Results}
\label{app:rna}

\begin{table}[ht]
  \centering
  \caption{Held-out \textsc{xpt 68 nt} online GRPO comparison (seeds $\{41,53\}$ mean, hyperparameters frozen on dev seed 29, repaired $t=1$ reference). Zero online configs met the pre-registered calibration line ($\ge 95\%$ entropy and $\ge 90\%$ WC).}
  \resizebox{\linewidth}{!}{%
  \begin{tabular}{lccccccc}
    \toprule
    Method (Held-Out $\{41,53\}$) & 4-Step Hit & 8-Step Hit ($s=41/53$) & 16-Step Hit & 8-Step WC & 8-Step Ent.\ (Loss nats) & 8-Step $\TV\downarrow$ & 5-Grid Span pp \\
    \midrule
    \textbf{\textsc{Rev-MI-Block} (offline)} & 22.46\% & 22.83\% ($15.09 / 30.57$) & 22.75\% & \textbf{99.85\%} & \textbf{99.04\%} (\textbf{0.90}) & 0.5070 & \textbf{5.91} \\
    \textsc{DoMinO-GRPO-Fix} ($\KL=0.01$) & 0.00\% & 0.51\% ($0.29 / 0.73$) & 0.93\% & 12.96\% & 99.87\% (0.12) & 0.9419 & 0.93 \\
    \textsc{FlowMap-GRPO-Fix} ($\KL=0.01$) & 35.35\% & \textbf{35.72\%} (\textbf{71.44 / 0.00}) & \textbf{37.52\%} & 42.16\% & 88.22\% (11.10) & 0.5637 & 18.12 \\
    \textsc{FlowMap-GRPO-Fix} ($\KL=0.00$) & \textbf{38.65\%} & \textbf{32.91\%} ($26.27 / 39.55$) & 28.88\% & 82.42\% & 86.50\% (12.73) & \textbf{0.4062} & 10.45 \\
    \bottomrule
  \end{tabular}}
\end{table}

\begin{figure}[!htbp]
  \centering
  \includegraphics[width=\linewidth]{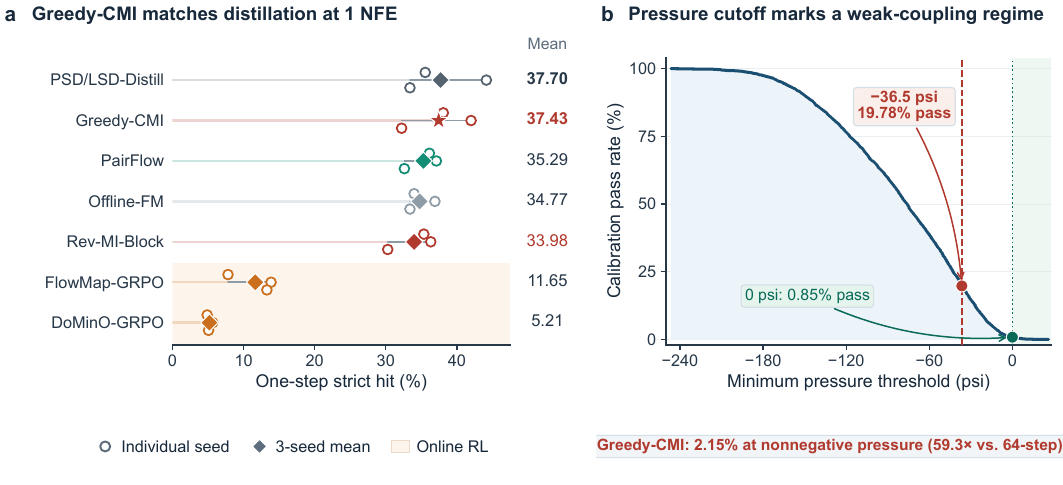}
  \caption{\textbf{On \textsc{Balerma-64}, one-step \textsc{Greedy-CMI} and distillation achieve similar hit rates.}
(a) Circles are the three held-out seeds and diamonds are their means. Hits require both the relative pressure criterion and low cost.
(b) Among 4,096 calibration draws, 19.78\% clear the selected $-36.5$ psi cutoff but only 0.85\% reach nonnegative pressure. The separate 2.15\% figure applies to generated \textsc{Greedy-CMI} outputs. These network scores do not certify water supply safety.}
  \label{fig:balerma}
\end{figure}

\begin{figure}[!htbp]
  \centering
  \includegraphics[width=\linewidth]{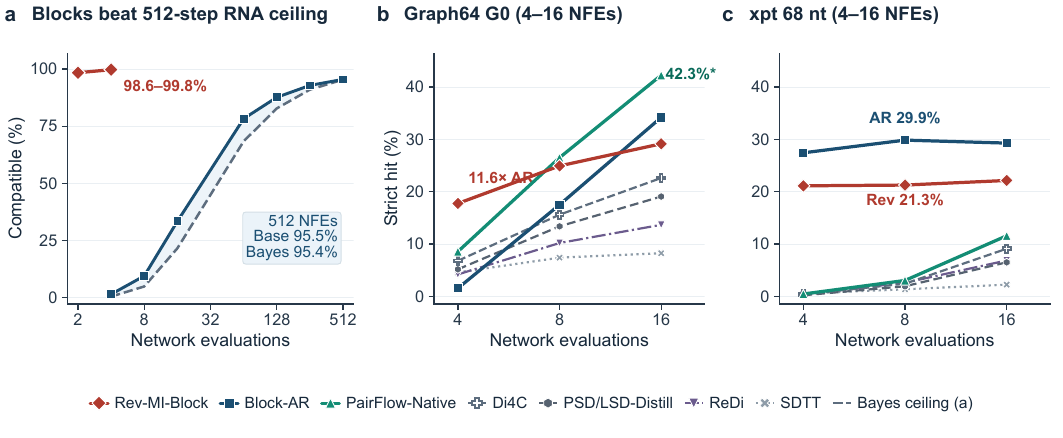}
  \caption{\textbf{Exact two-state Bayes RNA ceiling certification and cross-domain iso-NFE comparison.}
(a) Frozen \textsc{xpt} base tracks the exact two-state Bayes oracle ($95.51\%$ vs.\ $95.41\%$ at 512 steps), while blind \textsc{Rev-MI-Block} breaks the ceiling in 2--4 steps ($98.55\%$--$99.79\%$ wobble-inclusive).
(b,c) Three-seed mean strict hit rates at 4, 8, and 16 NFEs on \textsc{Graph64 G0} and \textsc{xpt 68 nt} versus \textsc{SDTT}, \textsc{Di4C}, \textsc{ReDi}, \textsc{PSD/LSD-Distill}, and single-seed ($s=29$) \textsc{PairFlow-Native}.}
  \label{fig:bayes-cross}
\end{figure}

\section{Same-GPU Timing and 10.11M Reverse-Order Audit Ledger}
\label{app:audit}

\begin{table}[ht]
  \centering
  \caption{Same-GPU uncontended inference timing (NVML + \texttt{nvidia-smi} verified $0\%$ external SM; never mixing A800 and H200 across ratios; median ms/batch excluding weight load and external scoring).}
  \resizebox{\linewidth}{!}{%
  \begin{tabular}{llcccc}
    \toprule
    Benchmark (Batch) & GPU Hardware & Ours (1- or 4/8-Step) & Iso-NFE Peer & Iso-Quality / Long Ref. & Ratio (Same GPU) \\
    \midrule
    \textsc{QM9} (512) & H200 NVL & \textsc{Greedy-CMI} (1): \textbf{5.22 ms} & 1-step peers: 5.10--5.64 ms & \textsc{PairFlow-Native} (16): 81.03 ms & \textbf{15.5$\times$} (iso-quality) \\
    \textsc{Parity8--Net3} (1,024) & A800 80GB & \textsc{Greedy-CMI} (1): \textbf{6.16--8.76 ms} & --- & \textsc{Teacher-64}: 265.8--498.3 ms & \textbf{40.9--56.9$\times$} (latency ratio) \\
    \textsc{Balerma-64} (512) & A800 80GB & \textsc{Greedy-CMI} (1): \textbf{11.50 ms} & --- & \textsc{Teacher-64}: 681.94 ms & $59.3\times$ (vs.\ 64-step) \\
    \textsc{Graph64 G1--G3} (512) & A800 80GB & \textsc{Rev-MI-Block} (4/8): \textbf{42.6--43.2 / 84.5--85.0 ms} & \textsc{PSD/LSD} (4): 43.3 / \textsc{Off-FM} (8): 85.9 ms & \textsc{Teacher-128}: 1,368 ms & $31.6$--$32.1\times$ / $16.1$--$16.2\times$ \\
    \textsc{xpt 68 nt} (512) & A800 80GB & \textsc{Rev-MI-Block} (4/8): \textbf{44.76 / 88.31 ms} & \textsc{PSD/LSD} (4): 45.24 / \textsc{Off-FM} (8): 89.64 ms & \textsc{Teacher-128}: 1,427.7 ms & $31.9\times$ / $16.2\times$ \\
    \bottomrule
  \end{tabular}}
\end{table}

\paragraph{Independent Reverse-Order Audit Ledger (\textbf{10,107,844} Endpoints, Zero Flips).}
Every formal evaluation batch across all stages was re-scored in reverse order inside an isolated process using native evaluators:
(1) Native \textsc{EPANET 2.2} (\textsc{Net3} + \textsc{Balerma-64}): \textbf{3,077,828} evaluations ($114.8\text{M}$ nodal pressures), \textbf{0 flips}, max pressure diff $0.0\text{ psi}$;
(2) \textsc{Graph64 G0--G3} and native \textsc{ViennaRNA 2.7.2} (\textsc{xpt 68 nt}): \textbf{4,627,712} evaluations (including $172{,}032$ Stage G \textsc{SDTT}/\textsc{Di4C} checks), plus $516{,}096$ prefix backtracking checks and $7{,}938{,}048$ discrete transition replays, \textbf{0 flips}, max reward diff $1.11\times 10^{-16}$;
(3) Native \textsc{RDKit} (\textsc{ZINC-250k} + \textsc{QM9} Stage G + \textsc{QM9} routing probe): \textbf{2,402,304} evaluations ($4{,}096 + 849{,}920 + 1{,}548{,}288$; $3{,}317{,}760$ token replays; 7 rare RDKit re-sanitization edge cases verified identically via native descriptors), \textbf{0 flips}, max reward diff $2.22\times 10^{-16}$.
Combined total: \textbf{10,107,844 independently reverse-audited endpoints with zero label flips}, backed by SHA-256 manifests across all frozen artifact directories.

\end{document}